\pdfoutput=1
\documentclass[11pt]{article}
\usepackage[preprint]{acl}
\newif\ifanonymous \anonymousfalse  

\author{
  Virgile Rennard \\
  MIT \\
  \texttt{vrenn@mit.edu}
  \And
  Christos Xypolopoulos \\
  \'Ecole Polytechnique \\
  \texttt{cxypolop@lix.polytechnique.fr}
}

\usepackage{times}
\usepackage{latexsym}
\usepackage[T1]{fontenc}
\usepackage[utf8]{inputenc}
\usepackage{microtype}
\usepackage{inconsolata}
\usepackage{graphicx}
\usepackage{booktabs}
\usepackage{amsmath}
\usepackage{enumitem}
\usepackage{xurl}
\usepackage{placeins}
\setlist{nosep,leftmargin=*}

\title{Synthetic Identities as Demographic Priors: Anchoring Digital Twins to Estimate Subgroup Opinion.}

\begin{document}
\maketitle

\begin{abstract}
Surveys serve a democratic purpose, letting the citizens express their opinion on a variety of topics, and giving a voice to minority groups that seldom have the opportunity to express themselves. However, small surveys often reach too few members of a demographic subgroup
to estimate how that group would answer. In this paper, we give a language model one
real result per question, the average distribution of answers in the
sample, and ask it to estimate the distribution for a subgroup such
as Republicans aged 65 and older. We evaluate these estimates against
held-out respondents from two U.S. surveys fielded after the models'
stated training cutoffs. With 100 respondents per question and a median of five per subgroup,
an estimator that combined LLMs with demographic regression
reduced squared error by 25--31\% compared with regression fitted to
the same 100 respondents. The combined estimator also outperformed regression in each
of 20 separately drawn 100-person samples per survey. 
\end{abstract}

\section{Introduction}

George Gallup described surveys as a democratization tool, a toll that lets us know what small population groups believe between elections. However, small groups are where samples are thinnest: a poll of 1,000 adults reaches about five Black Republicans (Appendix~\ref{app:details}). Large language models (LLMs) have been proposed as a cheap source of ``silicon samples'' for such groups \citep{argyle2023out}. A growing literature measures how well model answers match survey opinion distributions \citep{santurkar2023whose,durmus2024measuring,meister2024benchmarking} and how to steer models toward them \citep{zhao2024group,suh2025language}. It also documents serious problems: prompt sensitivity and response biases \citep{bisbee2024synthetic,tjuatja2024llms,dominguezolmedo2024questioning}, flattened or misportrayed identity groups \citep{wang2025misportray}, and intersectionality handled one demographic at a time \citep{rennard2026intersectional,bhavsar2026identities}.

Two features of these evaluations limit what they tell a practitioner. First, they compare model output with survey results that were public before training, so agreement may partly reflect memorised toplines \citep{sainz2023nlp}. Second, they rarely compare with the statistics an analyst would actually use. Anyone with a small real sample can already estimate subgroup opinion by multilevel regression and poststratification (MRP; \citealp{park2004bayesian}), so a model is useful only if it beats that.

\begin{figure*}[t]
\centering
\includegraphics[width=\textwidth]{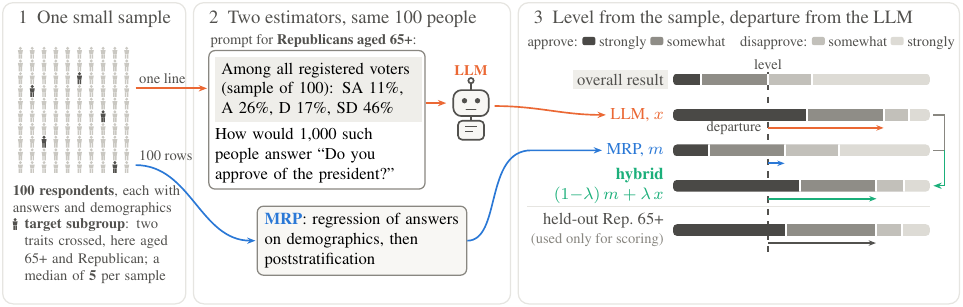}

\caption{Method overview Estimating presidential approval among Republicans aged 65+ for the illustrative NORC target in Figure 1(a). From the same 100 respondents, the LLM receives the overall response distribution and MRP uses the individual responses and demographics. The hybrid gives the LLM estimate 94\% weight. Bars show all four response categories. Arrows below the bars show the difference in total approval (strongly or somewhat approve) from the sample’s overall approval share (dashed line). Figure 1(b) shows the smaller, median gain.}\label{fig:pipeline}
\end{figure*}

We therefore treat the model as an estimator rather than a respondent, and more precisely as a \emph{demographic prior}, in the informal, predictive sense. Previous papers \citep{rennard2026intersectional,bhavsar2026identities} show that LLMs fail to replicate intersectional identities at two points, the average level of each individual demographics, and their composition. In this paper the real sample supplies the population level, that is, the overall answer distribution for the question; the model then supplies how a subgroup departs from it, eliciting information the model may have been taught during pretraining, creating information a small sample cannot estimate. \textbf{We ask whether this division of labor improves on standard statistical uses of the same sample, by how much, and where it stops helping}. We measure accuracy as \emph{effective sample size} (ESS): the number of randomly drawn members of the subgroup whose answers would give an equally accurate estimate. We test on two surveys fielded after the models' training cutoffs, with whole waves and surveys held out and every tuning choice fixed on earlier surveys. Figure~\ref{fig:pipeline} summarizes the pipeline.

\begin{figure}[t]
\centering\small
\resizebox{\columnwidth}{!}{\begin{tabular}{@{}lcccccc@{}}
\toprule
\multicolumn{7}{@{}l}{\emph{(a) Illustrative: Republicans 65+, presidential approval}} \\
 & SA & A & D & SD & & TV \\
\midrule
Held-out reference & 44 & 35 & 10 & 11 &  & -- \\
Sample overall (as is) & 11 & 26 & 17 & 46 &  & 0.41 \\
Opus, cold & 64 & 25 & 6 & 5 &  & 0.20 \\
Opus, shown sample overall & 52 & 30 & 10 & 8 &  & 0.08 \\
MRP on the sample & 14 & 29 & 21 & 35 &  & 0.34 \\
Hybrid & 50 & 30 & 11 & 10 &  & 0.06 \\
\midrule
\multicolumn{7}{@{}l}{\emph{(b) Median gain: White 18--29, satisfaction with the country}} \\
 & CS & VS & SS & NT & NA & TV \\
\midrule
Held-out reference & 7 & 9 & 24 & 31 & 29 & -- \\
Sample overall (as is) & 3 & 10 & 19 & 30 & 38 & 0.09 \\
Opus, shown sample overall & 3 & 8 & 20 & 33 & 36 & 0.08 \\
MRP on the sample & 3 & 10 & 18 & 31 & 39 & 0.10 \\
Hybrid & 3 & 9 & 20 & 33 & 36 & 0.08 \\
\bottomrule
\end{tabular}
}
\caption{Two NORC targets, $n=100$. (a) Chosen for illustration: presidential approval (SA/A/D/SD: strongly or somewhat approve or disapprove). Cold, Opus overshoots; shown the sample's overall result, it lands close to the held-out reference, while MRP barely moves off the overall result. (b) The median NORC target by the hybrid's gain over MRP: satisfaction with the country (CS, VS, SS, NT, NA: completely to not at all). The typical gain is small. Hybrid: the shown estimate stacked with MRP (Section~\ref{sec:est}). TV: total-variation distance.}\label{fig:example}
\end{figure}

\paragraph{Contributions.}
\begin{itemize}
\item An evaluation of subgroup opinion estimation whose target values postdate the models' training cutoffs. It has 3,168 held-out test targets from two surveys fielded after the models' cutoffs, 1,728 targets in rare NORC cells, and 1,848 development targets from 14 public Pew waves.
\item A decomposition of what anchoring does. With no added information, frontier models are worse at inferring subgroups on the post-cutoff surveys than guessing the average of every subgroups. Anchored, the models beat the generalization of the average result by 1.2--2.6$\times$.
\item Stacked with MRP fitted to the same 100 respondents, Opus's anchored estimate is worth 1.33--1.45$\times$ MRP's interviews on the post-cutoff surveys (four other models: 1.06--1.32$\times$, all models exhibit stronger results than baselines, Opus 5.5 is used as the flagship throughout this study), 25--31\% less squared error. It beats five multilevel MRPs with variances estimated from the sample, MRP with demographic-specific priors learned on earlier surveys, and MRP with penalties chosen per question on the test data. The hybrid also beat a simpler baseline called the arithmetic anchor. This baseline starts with the survey’s overall result and adds part of the gap between Opus’s predictions for the subgroup and for the population as a whole. Opus makes both predictions without seeing the survey results.

\item Limits of the prior. Gains shrink with sample size and are undetectable where the previous wave asked the question. Subgroup breakdowns from the same small sample erase them on all three surveys: the model discounts the breakdowns, but by too little. The gain depends on the model and, for GPT-6.2 Sol, slightly on the prompt.
\end{itemize}
\section{Related Work}

\paragraph{LLMs as survey respondents.}
Silicon sampling prompts language models with demographic profiles to simulate survey responses \citep{argyle2023out}. OpinionQA evaluates how closely model answers match the Pew survey distributions we use for development \citep{santurkar2023whose}. Subsequent work has measured agreement across countries \citep{durmus2024measuring} and demographic groups \citep{meister2024benchmarking}, and explored ways to improve it through in-context examples from the target group \citep{simmons2024assessing,zhao2024group} and fine-tuning on survey distributions \citep{suh2025language}. Model answers can be sensitive to answer order and question framing \citep{dominguezolmedo2024questioning,tjuatja2024llms}, miss relationships between survey variables \citep{bisbee2024synthetic}, and misrepresent the groups they are prompted to portray \citep{wang2025misportray}. In survey imputation, a recent comparison found that in-context imputation performed at best on par with multiple imputation \citep{holtdirk2026imputation}.

\paragraph{LLMs with small survey samples.}
\citet{huang2025respondents} ask how many human respondents a model's predictions are worth. \citet{krsteski2026valid} use a fixed budget of human responses to correct simulations. In a preregistered comparison with small samples, multilevel regression outperformed unanchored synthetic respondents \citep{kim2026partial}. We estimate answer distributions for groups defined by two characteristics, such as Republicans aged 65 and older. We give the LLM the overall result from a small sample, fit the regression baseline to the individual responses from those same people, and evaluate both against held-out respondents.

\paragraph{Small-area estimation.}
Survey statisticians use multilevel regression and poststratification (MRP) \citep{gelman1997poststratification,park2004bayesian,ghitza2013deep,gao2021improving,goplerud2024reevaluating} and area-level models \citep{fay1979estimates} to share information across groups and stabilize estimates when few members of a group are sampled. We evaluate a Fay--Herriot model that combines the direct subgroup estimate with a model-based estimate using data-driven weights (Appendix Table~\ref{tab:fh}). Our main hybrid uses two-predictor stacking \citep{ornstein2020stacked} to combine the regression estimate with the LLM estimate obtained after showing it the sample's overall result.
\section{Task, Data and Metric}\label{sec:task}

\paragraph{Task.} A \emph{target} is the answer distribution of a two-feature cell (e.g., age 65+ $\times$ Republican) on one single-choice question. Within each survey, respondents are split at random into thirds. Everything an estimator sees comes from the first third; the other two thirds are the held-out reference, as two halves with weighted distributions $p_A$ and $p_B$. Small samples of $n$ respondents are drawn from the first third with probability proportional to the survey weight.

\paragraph{Data.} Table~\ref{tab:data} lists the surveys. Two were fielded after every model's stated training-data cutoff (June 2026 or earlier, per the providers' model documentation): the Census Household Trends and Outlook Pulse Survey \citep{census2026htops} and NORC's Civic Health and Elections Project \citep{norc2026chep}. The Pew American Trends Panel waves \citep{pew2021atp,santurkar2023whose} are public and widely used, so we use them for development, as part of NORC's tuning data and for a familiarity contrast. Demographics are age, gender, race and ethnicity, education and income, plus party and religion on Pew and NORC.

\begin{table}[t]
\centering\small
\resizebox{\columnwidth}{!}{%
\begin{tabular}{@{}llrl@{}}
\toprule
Survey & Fieldwork & Targets & Role \\
\midrule
Pew ATP, 14 waves & 2017--21 & 1,848 & development \\
Census HTOPS, July & Jul--Aug 2026 & 928 & tuning \\
Census HTOPS, Sept. & Sep--Oct 2026 & 1,008 & test \\
NORC CHEP & Oct--Nov 2026 & 2,160 & test \\
NORC, 16 further cells & & 1,728 & rare groups \\
\bottomrule
\end{tabular}}
\caption{Surveys. Of the 1,008 September targets, 928 are on questions also asked in July; NORC questions have no earlier wave. Rare groups: cells under 1\% of voters.}\label{tab:data}
\end{table}

\paragraph{Metric.}
Effective sample size (ESS) is the number of randomly sampled subgroup
members per target needed to match an estimator's accuracy; in other words, an ESS of 50 means you would need to interview 50 black republicans to have an estimation of the distribution as accurate as the one generated. A single
held-out reference is noisy, so even a perfect prediction can have positive squared error against it. We instead take the dot product of the prediction errors against two independent reference halves. The prediction error is shared across halves, while independent sampling noise cancels on average. This correction is approximate for our survey-weighted proportions.

A direct estimate from $m$ subgroup members has expected squared error
$(1-\lVert p_t\rVert^2)/m$, where $p_t$ is the answer distribution
represented by the survey's weighted respondents. Matching total error
across targets gives
\[
\mathrm{ESS} =
\frac{\sum_t (1-p_{At}\cdot p_{Bt})}
     {\sum_t (e_t-p_{At})\cdot(e_t-p_{Bt})}.
\]

We compute 95\% intervals for ESS ratios from 2,000 bootstrap resamples
of whole question families (the same item across Census waves, a NORC
block, or a Pew question). Two-way intervals also resample subgroups or
rosters. If an interval excludes one, we report the ratio as
\emph{above} or \emph{below} one. If it includes one, we report
\emph{equivalent} when it lies entirely within $[0.80,1.25]$ and
\emph{not distinguishable} otherwise. Paired squared error against the
pooled reference and mean total-variation distance give the same
conclusions for the hybrid versus MRP (Appendix Table~\ref{tab:agree}).

\section{Estimators}\label{sec:est}

\paragraph{Prompts.} Each model receives one message with the cell's two features, the question and options, and asks for the counts of 1,000 such people across the options as JSON (Appendix~\ref{app:prompt}). \emph{Cold} prompts contain nothing else; unlike the others, they do not name the population. \emph{Anchored} prompts add one line with the overall result, that is, the distribution of the entire population surveyed, either from the full first third or from an $n$-person sample (``Among all registered voters (sample of 100 respondents): \ldots'').

\paragraph{A worked prompt example.}
In Figure~\ref{fig:example}, we estimate presidential approval among
Republicans aged 65 or older. The model sees the subgroup, the
question, and its four answer options. The anchored prompt adds the
following survey result.

\begin{quote}
Among all registered voters (sample of 100 respondents): Strongly
approve 11\%, Somewhat approve 26\%, Somewhat disapprove 17\%,
Strongly disapprove 46\%.
\end{quote}

The model returns four counts that sum to 1,000, which we convert
to percentages for the subgroup. The overall-only baseline uses
the four percentages above for every subgroup. MRP instead uses
the individual answers and demographics of those same 100 people.
We score all three methods against the answers of held-out
respondents in the target subgroup.

\paragraph{Models.} Claude Opus 5.5 (effort ``low''), Claude Sonnet 5.5, GPT-6.2 Sol (reasoning ``low''), OpenAI's small GPT-6 Luna, Google's Gemini 4 Carbon. All calls were submitted on 1--3 December 2026, in the order recorded in our analysis log, with default sampling settings (temperature 0 locally); frontier models went through batch interfaces (Appendix~\ref{app:impl}).

\paragraph{Statistical baselines.} \emph{Overall as is} uses the same answer distribution for every subgroup. For example, if 40\% of the sample approves of the president, this baseline predicts 40\% approval for every compositional demographics. \emph{MRP} fits a multinomial logistic regression to the individual
survey responses. It uses each demographic characteristic and each
pair of characteristics, such as age and party, to predict how
people answer. We use separate ridge penalties for individual
characteristics and their interactions to stabilize the estimates.
To get a subgroup prediction, we average the predictions for the
demographic profiles in that subgroup, weighting each profile by
how common it is in the first third of the survey. This averaging
step is called poststratification. Section~\ref{sec:frozen} also
tests versions that estimate how much to shrink from the sample. \emph{Hybrid} takes a weighted average of MRP's estimate $m$ and
the LLM's estimate $x$ after it sees the sample's overall result. The final estimate is $(1-\lambda)m+\lambda x$. For example, $\lambda=0.9$ gives 90\% of the weight to the LLM and 10\% to MRP. We fit $\lambda\in[0,1]$ by least squares on the tuning data.

\paragraph{Frozen tuning.} MRP penalties, $\lambda$ and interval scales are fitted only on surveys fielded before the test survey (the rare groups excepted; Section~\ref{sec:frozen}). Census September is tuned on July, each Pew wave on earlier waves, and NORC on Census and Pew together, a cross-survey test. None of these contains a post-cutoff cell defined by party.

\section{Results}

\subsection{The anchor fixes the level and the direction}\label{sec:anchorres}

\begin{table}[t]
\centering\small
\resizebox{\columnwidth}{!}{\begin{tabular}{@{}llccccc@{}}
\toprule
 & & \multicolumn{3}{c}{ESS} & Shown \\
\cmidrule(lr){3-5}
Survey & Model & cold & shown & as is & vs.\ as is \\
\midrule
Pew & Opus 5.5 & 29 & 109 & 33 & 3.30 {\scriptsize[2.72, 3.99]} \\
 & Sonnet 5.5 & 16 & 67 &  & 2.04 {\scriptsize[1.65, 2.50]} \\
 & GPT-6.2 Sol & 25 & 93 &  & 2.81 {\scriptsize[2.46, 3.24]} \\
 & GPT-6 Luna & 13 & 48 &  & 1.47 {\scriptsize[1.12, 1.82]} \\
\midrule
Census & Opus 5.5 & 27 & 113 & 44 & 2.56 {\scriptsize[2.00, 3.35]} \\
 & Sonnet 5.5 & 23 & 94 &  & 2.13 {\scriptsize[1.63, 2.80]} \\
 & GPT-6.2 Sol & 27 & 99 &  & 2.23 {\scriptsize[1.77, 2.87]} \\
 & GPT-6 Luna & 16 & 64 &  & 1.44 {\scriptsize[1.15, 1.83]} \\
\midrule
NORC & Opus 5.5 & 24 & 106 & 49 & 2.15 {\scriptsize[1.77, 2.58]} \\
 & Sonnet 5.5 & 19 & 62 &  & 1.27 {\scriptsize[1.02, 1.59]} \\
 & GPT-6.2 Sol & 22 & 93 &  & 1.89 {\scriptsize[1.54, 2.32]} \\
 & GPT-6 Luna & 16 & 58 &  & 1.17 {\scriptsize[1.01, 1.39]} \\
 & Gemini 4 Carbon$^a$ & 20 & 59 &  & 1.21 {\scriptsize[0.93, 1.64]} \\
\bottomrule
\end{tabular}
}
\caption{Anchoring. ESS of each model's estimate. Cold is the ESS of a model when asked to predict a subgroups distribution with no added information. Shown is when an LLM is given the average distribution for the question (from a third of respondents). \textit{As is} is using that average as the answer for each subgroups. Last column: ratio of ESS, shown vs.\ as is, with 95\% interval. Census pools July and September. Models are worse at predicting the distributions than simply using the average. Once given the average distribution, they are up to 4 times better at understanding subgroups. $^a$Run on NORC only (Appendix~\ref{app:robust}).}\label{tab:anchor}. 
\end{table}

Table~\ref{tab:anchor} shows the anchor alone. Cold, every model is worth 13--29 interviews per cell, less than the average distribution result used as the estimate. Shown that result, the four main models improve 3.2- to 4.4-fold and beat it by 1.2--3.3$\times$; mean TV distance falls from 0.11--0.15 cold to 0.06--0.09. Opus has the highest ESS on every survey and Luna the lowest.

\begin{figure}[t]
\centering
\includegraphics[width=\columnwidth]{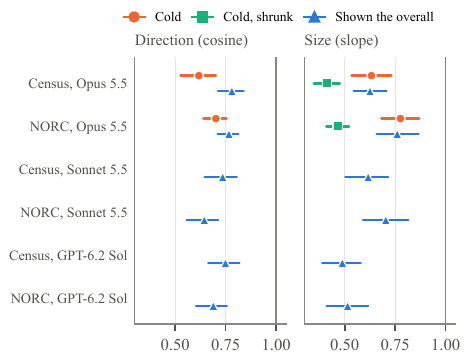}
\caption{A subgroup shift is the difference between the subgroup's answer percentages and the overall result. Direction (left) measures how well the model predicts which answers become more or less common (1 = perfect alignment). Size (right) measures how much of the observed shift the model captures (0.75 = 75\%). Showing Opus the overall result anchors its predictions (blue) and improves their direction. The arithmetic anchor scales the cold shift (orange), changing its size (green) while preserving its direction. Bars show 95\% bootstrap intervals.}\label{fig:departure}
\end{figure}

\paragraph{What the anchor changes.} We split each prediction into both a level, that is, the population's overall distribution, and a departure, that is, how the subgroup moves away from it (Figure~\ref{fig:departure}). Cold, Opus's larger error is the level: its answer for the whole population is off by a mean TV of 0.09--0.10. Its noise-corrected squared error, summed over targets, is 35.2 on Census and 57.4 on NORC. The cold cell prompts do not name the population. Re-run with that line, and with the population answer averaged over two draws (pre-specified), the level term is still 85--103\% of the total. Opus's cold departures are only partly in the right direction (cosine 0.62--0.70; 0.67--0.73 with the population line) and, along the true direction, 0.63--0.78 of the true size. Showing Opus the overall result raised its direction score from 0.62–0.70 to 0.77–0.78, while the size of its predicted shifts stayed similar (0.63–0.78 before anchoring and 0.63–0.76 after). The squared error in those subgroup shifts fell from 16.6 to 8.3 on Census and from 18.9 to 13.1 on NORC. The model thus revises which way the group leans, not only the level and scale. Shrinking the cold departures keeps their direction and makes them too small (0.41--0.47). That shrinkage is the tuned arithmetic anchor: the real overall result plus a fitted share of the model's cold cell answer minus its own cold population answer. With the full first third and that share frozen on earlier data, Opus prompted with the result beats it on Census (1.29$\times$ [1.07, 1.61]) and is equivalent to it on NORC (1.10$\times$ [1.00, 1.20]).

\subsection{Small samples, tuned on other data}\label{sec:frozen}

\begin{table*}[t]
\centering\small
\resizebox{\textwidth}{!}{\begin{tabular}{@{}lccccccc@{}}
\toprule
 & MRP & \multicolumn{4}{c}{Ratio of ESS to MRP on the same sample} & \multicolumn{2}{c}{Paired ratio to the arithmetic anchor} \\
\cmidrule(lr){3-6}\cmidrule(lr){7-8}
Test & ESS & Sample overall$^\dagger$ & Arithmetic anchor$^\dagger$ & Opus 5.5 alone & Hybrid & Opus alone$^\dagger$ & Hybrid$^\dagger$ \\
\midrule
NORC, $n{=}100$ & 44.2 & 0.79 {\scriptsize[0.70, 0.88]} & 1.23 {\scriptsize[1.09, 1.38]} & 1.38 {\scriptsize[1.15, 1.63]} & 1.43 {\scriptsize[1.20, 1.69]} & 1.12 {\scriptsize[0.98, 1.25]} & 1.16 {\scriptsize[1.03, 1.30]} \\
NORC, $n{=}400$ & 77.8 & 0.54 {\scriptsize[0.47, 0.64]} & 0.95 {\scriptsize[0.83, 1.09]} & 1.07 {\scriptsize[0.89, 1.29]} & 1.30 {\scriptsize[1.09, 1.54]} & 1.13 {\scriptsize[0.99, 1.28]} & 1.37 {\scriptsize[1.24, 1.52]} \\
Census Sept., $n{=}100$ & 39.3 & 0.80 {\scriptsize[0.68, 0.93]} & 1.05 {\scriptsize[0.86, 1.33]} & 1.45 {\scriptsize[1.16, 2.07]} & 1.45 {\scriptsize[1.16, 2.07]} & 1.38 {\scriptsize[1.11, 1.83]} & 1.38 {\scriptsize[1.11, 1.83]} \\
Census Sept., $n{=}400$ & 57.7 & 0.66 {\scriptsize[0.43, 0.89]} & 0.97 {\scriptsize[0.71, 1.21]} & 1.31 {\scriptsize[0.96, 1.84]} & 1.40 {\scriptsize[1.09, 2.02]} & 1.35 {\scriptsize[1.07, 1.96]} & 1.44 {\scriptsize[1.15, 2.24]} \\
Pew, $n{=}100$ & 32.2 & 0.74 {\scriptsize[0.67, 0.83]} & -- & 1.94 {\scriptsize[1.60, 2.31]} & 1.93 {\scriptsize[1.61, 2.27]} & -- & -- \\
Pew, $n{=}400$ & 58.6 & 0.51 {\scriptsize[0.44, 0.60]} & -- & 1.51 {\scriptsize[1.20, 1.87]} & 1.60 {\scriptsize[1.36, 1.87]} & -- & -- \\
\midrule
NORC, 20 rosters of 100 & 39.8 & 0.82 {\scriptsize[0.77, 0.86]} & 1.22 {\scriptsize[1.14, 1.30]} & 1.31 {\scriptsize[1.19, 1.45]} & 1.35 {\scriptsize[1.23, 1.49]} & 1.07 {\scriptsize[1.01, 1.15]} & 1.10 {\scriptsize[1.04, 1.18]} \\
Census Sept., 20 rosters of 100 & 36.1 & 0.82 {\scriptsize[0.76, 0.88]} & 1.12 {\scriptsize[1.01, 1.24]} & 1.33 {\scriptsize[1.19, 1.51]} & 1.33 {\scriptsize[1.19, 1.51]} & 1.19 {\scriptsize[1.07, 1.35]} & 1.19 {\scriptsize[1.07, 1.35]} \\
NORC groups under 1\%$^b$, $n{=}100$ & 43.9 & 0.91 {\scriptsize[0.82, 1.00]} & 1.45 {\scriptsize[1.26, 1.72]} & 1.54 {\scriptsize[1.25, 1.97]} & 1.57 {\scriptsize[1.36, 1.83]} & 1.06 {\scriptsize[0.92, 1.23]} & 1.08 {\scriptsize[0.96, 1.20]} \\
\bottomrule
\end{tabular}
}
\caption{Small samples on held-out waves and surveys (Opus 5.5), tuning on earlier data. ESS of MRP on the sample, and ratios of ESS with 95\% intervals from one seeded two-way bootstrap over question families and cells (for rosters, over rosters and question families; MRP ESS averaged over rosters). The arithmetic anchor adds a fitted share of Opus's cold cell answer minus its own cold population answer to the sample's overall result (not available for Pew). Last two columns: paired ratios to that anchor. Rosters: the same 100 people answer every question; 20 per survey. $^\dagger$Post hoc, as are the two-way intervals. $^b$Tuned on NORC's ordinary cells (share 0.68), not on earlier surveys; its MRP (43.9) is a separate fit. GPT-6.2 Sol, with question-family intervals, in Appendix Table~\ref{tab:frozenfull}.}\label{tab:frozen}
\end{table*}

Table~\ref{tab:frozen} tests whether Opus improves on MRP, the traditional baseline, when both use the same 100 survey respondents. The median subgroup (composition of demographics) had only five respondents per question. MRP reached the accuracy of directly surveying 32--44 people per subgroup. Adding Opus increased effective sample size (ESS) by 45\% on Census and 43\% on NORC, equivalent to about 30\% lower squared error. On Pew, ESS increased by 93\%. Using the average distribution result for every subgroup performed worse than MRP.
The arithmetic anchor goes further. It uses Opus's answers without survey data to estimate how a subgroup differs from the population, then adds a scaled version of that difference to the real overall result. This adjustment can be reused across samples. It accounted for most of the gain on NORC, where it increased ESS by 23\% over MRP. Showing Opus the overall result directly improved on the arithmetic anchor by 38\% on Census. On NORC, the hybrid improved on it by 16\%
in the main test and 10\% across 20 independently drawn samples. The hybrid weights were set using earlier surveys. At 100 respondents, the weight on Opus was 94\% on NORC and 100\% on Census, so the Census estimate came entirely from anchored Opus. Lower weights would have performed better on the test data. At 400 respondents, the hybrid still increased ESS by 30--60\% over MRP, while the comparison between Opus alone and MRP was inconclusive on both post-cutoff surveys. A
design-based correction puts the Census gain at 30\% in ESS
(Appendix~\ref{app:robust}).

\paragraph{Unweighted samples.} Our samples are drawn in proportion to the survey weights. Drawn with equal probability instead (pre-specified), Opus's hybrid still beats MRP fitted to the same sample (1.61--1.67$\times$; Appendix~\ref{app:round3}), but post stratification barely moved the shown overall.

\paragraph{One sample for the whole questionnaire.}
In the main experiment, we drew a fresh sample of 100 people for each question. We also tested what happens when the same 100 people answer every question. We drew 20 such samples per survey (Appendix Figure~\ref{fig:rosters}). The Opus hybrid beat both MRP and the arithmetic anchor in every sample. Compared with MRP, its ESS gains ranged from 19\% to 65\% on NORC and from 11\% to 58\% on Census. Pooling the samples, the gains were 35\% on NORC and 33\% on Census. All samples from a given survey shared the same questions, subgroups, and held-out reference, so this check measures how much the gain depends on who was sampled. In the main experiment, prediction intervals calibrated on earlier surveys contained the held-out values 93--97\% of the time (Appendix Table~\ref{tab:fh}).

\paragraph{Stability across model calls.}
In a post hoc check, we compared Opus's answers when the same prompt
appeared in multiple samples. The answers differed by 0.004 in mean
total variation on Census and 0.013 on NORC. For comparison, the
hybrid's mean error against the held-out reference was 0.08--0.09
in total variation.

\paragraph{Could a stronger MRP close the gap?}
MRP pulls subgroup estimates toward the overall result when few subgroup members are sampled. For example, if approval is 40\% overall, MRP might pull a subgroup estimate of 60\% closer to 40\%. This is called shrinkage. We tested whether MRP would be more accurate if it predicted larger subgroup differences. A calibration slope of 1 favors keeping the differences at their current size. With 100 respondents, both slopes were statistically consistent with 1 (1.04 on NORC and 1.23 on Census, Table~\ref{tab:mrp}).
We then gave MRP two ways to adjust its shrinkage. First, we tested five multilevel versions that learn how much to shrink from the sample itself (Appendix~\ref{app:mlm}). With 100 respondents, they tended to predict subgroup differences that were too large. Even against the best version selected on each test survey, the hybrid had 49\% higher ESS on NORC and 74\% higher ESS on Census. Second, we let the original MRP use the held-out answers to choose how much to shrink for each question. This improved MRP's accuracy. The hybrid still had 22--23\% higher ESS with 100 respondents. With 400 respondents, the hybrid and this stronger MRP baseline were equivalent on NORC, and the Census comparison was inconclusive.

\paragraph{Rare groups.} We tested 16 NORC subgroups that each made up less than 1\% of
registered voters. Fourteen were defined by Asian American identity
and a second demographic characteristic. For 962 of the 1,728
subgroup--question pairs, the 100-person sample for that question
included zero members of the subgroup. MRP had an effective sample size (ESS) of 44 across these pairs. The
Opus hybrid increased ESS by 57\%. Anchored Opus alone improved on MRP
by 60\% when zero subgroup members were sampled and by 45\% when at
least one was sampled. The arithmetic anchor accounted for most of
the gain, increasing ESS by 45\% over MRP. The hybrid's ESS was 8\%
higher than the arithmetic anchor's (95\% interval $[-4\%, 20\%]$),
which met our equivalence criterion. We tuned the MRP penalty and
the model weight on NORC's more common subgroups.

\subsection{The exchange rate falls as samples grow}

\begin{figure*}[t]
\centering
\includegraphics[width=0.82\textwidth]{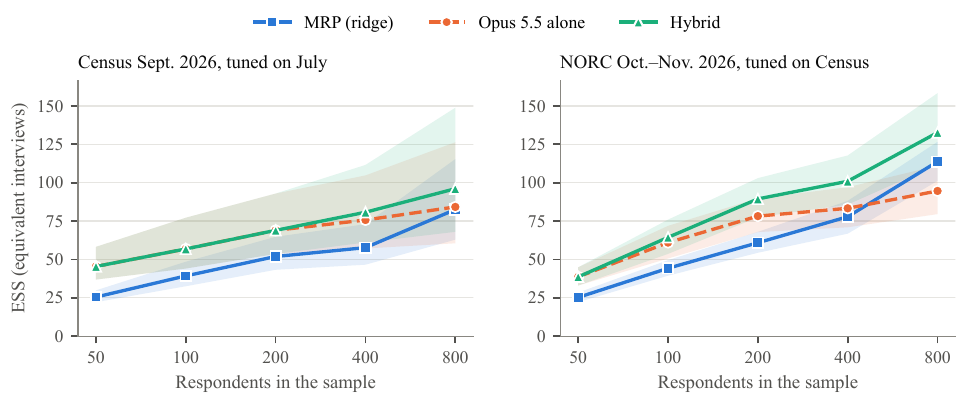}
\caption{ESS against sample size for MRP, Opus 5.5 alone and the hybrid, tuned on earlier data (NORC on Census only, post hoc). Bands: 95\% question-family intervals.}\label{fig:curve}
\end{figure*}
Figure~\ref{fig:curve} shows that the model helps most when the survey
is small. With 50 respondents, including about three per subgroup,
anchored Opus alone achieved 78\% higher ESS than MRP on Census and
53\% higher ESS on NORC. MRP caught up at around 400 respondents on
NORC and 800 on Census. The hybrid still improved on MRP at 400
respondents. At 800, it had 17\% higher ESS on NORC (95\% interval
$[2\%,32\%]$), and the Census comparison was inconclusive. The fitted
weight on Opus fell to 68--83\% at this sample size
(Appendix Table~\ref{tab:curve}).

\paragraph{How many survey respondents would match the hybrid?}
ESS measures accuracy in terms of responses from within a subgroup.
For survey planning, we also asked how many people MRP would need to
survey \emph{overall} to match the hybrid using 100 respondents. In a
post hoc analysis, we fit MRP on repeated samples of 100, 200, 400,
and 800 respondents and interpolated its accuracy curve. The hybrid
matched MRP on about 182 total respondents on NORC and 199 on Census.
The estimates varied across the 100-person samples, from 141 to 274 on NORC and from 128 to 337 on Census, an increase of up to more tha three times more respondants for similar confidence.

\begin{table*}[t]
\centering\small
\begin{tabular}{@{}llccccccc@{}}
\toprule
 & & \multicolumn{4}{c}{MRP, ESS} & MRP calibration & \multicolumn{2}{c}{Hybrid vs.} \\
\cmidrule(lr){3-6}\cmidrule(lr){8-9}
Survey & $n$ & Ridge & Factor priors & Multilevel$^a$ & Oracle$^b$ & slope & multilevel & oracle \\
\midrule
NORC & 100 & 44 & 40 & 42 & 52 & 1.04 {\scriptsize[0.88, 1.24]} & 1.49 {\scriptsize[1.31, 1.68]} & 1.22 {\scriptsize[1.08, 1.36]} \\
 & 400 & 78 & 73 & 83 & 95 & 1.31 {\scriptsize[1.21, 1.43]} & 1.22 {\scriptsize[1.10, 1.35]} & 1.07 {\scriptsize[0.96, 1.18]} \\
Census Sept. & 100 & 39 & 39 & 33 & 46 & 1.23 {\scriptsize[0.95, 1.52]} & 1.74 {\scriptsize[1.48, 2.15]} & 1.23 {\scriptsize[1.06, 1.47]} \\
 & 400 & 58 & 58 & 40$^c$ & 72 & 1.10 {\scriptsize[0.92, 1.29]} & 2.00 {\scriptsize[1.67, 2.51]} & 1.13 {\scriptsize[0.96, 1.34]} \\
\bottomrule
\end{tabular}

\caption{Stronger MRP baselines on the same samples (ESS). Ridge: the paper's MRP. Factor priors (post hoc): a prior variance per demographic, learned on earlier surveys. $^a$Best of five multilevel MRPs with variances estimated from the sample, chosen on the test data (post hoc): M1s, or $^c$M2. $^b$Penalties chosen per question on the held-out reference, an optimistic bound (grids in Appendix~\ref{app:impl}). Calibration slope: true departure from the overall result on MRP's (above 1: too much shrinkage). Last two columns: Opus's hybrid against them. 95\% question-family intervals.}\label{tab:mrp}
\end{table*}
\subsection{Prior survey waves, new questions, and model memory}
\label{sec:history}

For 92\% of September Census targets, the same question was asked in
July. When MRP could use the July subgroup estimates, adding Opus
produced nearly the same accuracy (ESS ratio 1.01, 95\% interval
$[0.88,1.16]$). A recent wave already provided useful evidence about
how each subgroup answered (Appendix Table~\ref{tab:history}).

In post hoc analyses at 100 respondents, Opus alone had 32\% higher
ESS than MRP on 16 Census questions with no published results before
July 2026. On NORC's 13 questions about AI, it had 49\% higher ESS.
Against the best tuned statistical baselines, however, all four
models gained less on new Census questions than on previously
published ones (Appendix Table~\ref{tab:familiar}). Gains were also
larger on the public Pew waves, which we used for development and
which differ from the test surveys in topics and field dates. The
test responses were collected after the models' stated training
cutoffs. Earlier surveys may have taught the models how
demographic groups answer similar questions.

\subsection{More context can hurt}
\label{sec:context}

On Pew, showing Opus the subgroup's answers to ten other questions
raised its ESS from 29 to 36. The overall result for the question
being estimated helped much more (Appendix Table~\ref{tab:context}).
Subgroup breakdowns based on larger samples helped on NORC, with
mixed results elsewhere. Breakdowns from the same 100 respondents
reduced accuracy on all three surveys. They roughly halved Opus's
ESS and cut Sol's ESS by about 70\% on Census and NORC. Opus gave
noisier breakdowns less weight, though still more than their
precision warranted (Appendix Table~\ref{tab:rows}).

\subsection{Differences across models, prompts, and subgroups}
\label{sec:devs}

At 100 respondents, the hybrid increased ESS over MRP by 16--41\%
with GPT-6.2 Sol, 26--31\% with Claude Sonnet 5.5, and 6--8\% with
GPT-6 Luna. Sol and Luna often returned almost the same distribution
they were shown. Their estimates were within 0.02 total variation
of the overall result in 47--64\% of cases, compared with 6--20\%
for the other models. A pre-specified prompt asked Sol directly how
the subgroup differed from the overall result. This reduced the rate
to 12--19\% and brought Sol's NORC accuracy on par with Opus
(Appendix Table~\ref{tab:frozenfull} and Appendix~\ref{app:round3}).

The comparison between Gemini 4 Carbon and Opus was inconclusive on
Census. On NORC, Carbon had 33\% lower ESS than Opus, and Carbon's
hybrid was inconclusive against MRP (ESS ratio 1.10, 95\% interval
$[0.95,1.29]$). Even before seeing the overall result, Carbon's
estimated subgroup differences aligned less closely with the
held-out data than Opus's did. The weight learned on earlier surveys
still gave Carbon 82--83\% of the hybrid estimate
(Appendix Table~\ref{tab:gemini}).

Pooling questions within each subgroup, the Opus hybrid had lower
ESS than MRP in one of 16 Census groups, one of 20 NORC groups, and
zero of 16 rare groups. At the level of individual subgroup--question
pairs, the hybrid was farther from the pooled reference in 37--40\%
of cases. The two reference halves disagreed about which method was
closer more often on Census (35\%) than on NORC (15\%). Comparisons
by race were limited by the small number of White subgroups, with
one on NORC and two on Census (Appendix Table~\ref{tab:whogains}).

\section{Recommendations}

For an analyst with a small sample our recommendations would be the following:
(1) show the model one real result per question, the sample's overall result with its size, and no breakdowns from the same sample (they erased the gain on all three surveys);
(2) stack it with MRP, with $\lambda$ tuned on recent data the model cannot have seen; in our tests the tuned $\lambda$ exceeded the best value for every model, and no check we tried protected against a model that fails only on the new survey; where reusing cold calls is cheaper, the arithmetic anchor captures much of the gain on NORC;
(3) where the previous wave asked the question, use that wave instead;
(4) use the strongest model, check that it does not simply copy the shown result, and, where held-out data cover the groups of interest, compare it per group with MRP before relying on it;
(5) expect gains to fade beyond a few hundred respondents.

\section{Conclusion}

Cold, the frontier LLMs we tested are worse than a single real result at estimating subgroup opinion on new surveys. Anchored on that result, they act as a demographic prior. The sample fixes the level, and the model supplies the direction and size of group departures, more accurately than its rescaled cold answers on Census and about as well on NORC. On surveys fielded after the training cutoffs, with a median of five sampled members per subgroup, Opus 5.5's prior is worth 33--45\% more interviews per subgroup than the best regression we tried on the same 100 respondents, 25--31\% less squared error, or what that regression gets from about 180--200 respondents in all. It held in each of 20 independently drawn rosters per survey and in rare. Its value fades with more data; Gemini 4 Carbon's NORC departures are less well aimed than Opus's, which tuning on earlier data did not detect. Our evidence is for five proprietary models from three developers.

\section*{Limitations}

\emph{Estimand.} We measure agreement with each survey's weighted respondents. Shared selection error could change rankings against the population. NORC's sample is 61\% opt-in, and its public file does not identify the probability-panel respondents, so results cannot be split by sample source.

\emph{Models and prompts.} The main results use proprietary models with stated, not verifiable, training cutoffs. Open-weight models and Claude Haiku 5.5 were run only on the pilot wave, where none beat the result it was shown, and Gemini 4 Carbon only on the small-sample conditions, two prompt variants, NORC's cold and full-overall prompts and five NORC rosters. We use one main template, which asks for counts of 1,000 people rather than probabilities, with two variants on the post-cutoff surveys; the template and conditions were chosen on Pew, our development set. Surveys are English-language and US. We use one draw per prompt. Post hoc, identical prompts that recur across rosters give Opus draws 0.004 (Census) and 0.013 (NORC) apart in mean TV, against 0.08--0.09 for the hybrid's error, and a second draw of Opus's cold population prompt moves the level share by at most two points.

\emph{Design.} We report the spread of aggregate gains across rosters, not cell-level bias, MSE or coverage across them, and not signed bias by group. Census ratios are about a tenth lower under a design-based noise correction (1.30 rather than 1.45). We did not test samples above 800. Our main samples are self-weighting (drawn with probability proportional to the weight, with replacement); one equal-probability design moved the shown overall too little to test how the anchor behaves under strong selection. HTOPS is a panel whose public files scramble identifiers per release, so July and September may share respondents; that would favour the previous-wave estimator and understate what the model adds to it.

\emph{Baselines.} Our multilevel MRPs plug in variances estimated from the sample; we did not fit a fully Bayesian model that averages over them, and we fitted them on the main samples only, not on the rosters, rare groups or curve. Our hybrid uses one global share, not one that depends on cell size. We did not test the model's estimate as a covariate inside MRP \citep{kim2026partial}, or a non-LLM model that transfers group departures from other surveys through question text.

\emph{Process.} We kept a dated analysis log rather than a public registration. Most entries were written on the day of the model calls (Appendix~\ref{app:prereg} marks each result). Magnitudes are tied to the model versions tested. 

\section*{Ethics Statement}

The study collects no new human data. The surveys are public-use, de-identified files: Census and NORC files are public, and Pew files are used under Pew's terms through the OpinionQA release, with no respondent-level data redistributed. Code, prompts, all model outputs, split seeds and the dated analysis log are provided as supplementary material for release. We used large language model assistants to help conduct the experiments, implement the statistical baselines, and edit the manuscript. The authors take responsibility for the analyses, results, and final text.

\bibliography{refs}

\appendix

\section{Surveys, targets and harmonisation}\label{app:details}

Table~\ref{tab:datafull} lists the surveys and targets.

\begin{table*}[h]
\centering\small
\caption{Surveys and targets.}\label{tab:datafull}
\begin{tabular}{p{3.1cm}p{2.5cm}p{2.3cm}p{6.0cm}}
\toprule
Survey & Fieldwork & Respondents & Targets and use \\
\midrule
Pew ATP, 14 waves & 2017--2021 & 2,524--10,221 per wave & 1,848 targets (84 cells, 308 questions in 307 families: one question recurs in two waves); development set \\
Pew ATP, wave 26 & 2017 & 4,168 & 180 targets (6 cells, 30 questions); pilot \\
Census HTOPS 2607 & 15 Jul--3 Aug 2026 & 12,755 & 928 targets (16 cells, 58 questions); tuning set for 2609 \\
Census HTOPS 2609 & 9 Sep--12 Oct 2026 & 14,044 & 1,008 targets (16 cells, 63 questions); held-out wave; 20 rosters \\
NORC CHEP 2026 & 26 Oct--3 Nov 2026 & 113,020 registered voters & 2,160 targets (20 cells, 108 questions); 1,728 rare-cell targets; 20 rosters (5 also for Carbon) \\
\bottomrule
\end{tabular}
\end{table*}

\paragraph{Cells.} Two-feature cells were eligible if they had at least 30 respondents in each third. Cells were drawn in seeded random order, at most two per pair of dimensions. Pew used six cells per wave (three with party, three without); Census used 16 per wave; NORC used 20 (ten with party). Rare NORC cells are all two-feature cells under 1\% of weighted registered voters with at least 30 respondents in each third (in practice at least 114 in each third); 14 of the 16 are Asian American cells. NORC's party cells are five Republican, one Democratic and four Independent cells. Targets with fewer than 20 valid respondents in either scoring half were dropped (none in the main sets). For scale (Introduction): across the 15 Pew waves, Black Republicans (three-category party question) are 0.4--0.8\% of weighted adults, about five in a poll of 1,000.

\paragraph{Questions.} For Census, the questions are all single-choice items asked of everyone, with 2--11 options, excluding demographic, household and self-harm items. ``Did not answer'' is treated as missing. The four anxiety and depression items carry the standard stem. For NORC, they are all single-choice items answered by at least 90\% of respondents, excluding the respondent's own vote choice, voting method and vote intention, ballot measures, relationship and caregiver flags, partisan self-descriptions and items with state placeholders. Vote and ballot items were excluded because their options depend on the respondent's state and contests, and because vote estimation has its own established methods; the exclusion was made before any model answer was collected. Census questions were tagged new or repeated from earlier questionnaires and publication dates before any model answer was scored.

\paragraph{Demographic coding.} Census age comes from reported age, which the file bottom-codes at 25; the age cells are 18--29, 30--49, 50--64 and 65 and over, so respondents under 25 fall in 18--29. Census race and ethnicity has four groups: Hispanic of any race, and non-Hispanic White, Black and Asian. For previous-wave estimates from wave 2605, which asks a single combined race and ethnicity question, these were mapped to its categories. Repeated questions were matched across waves by variable name and identical answer options. NORC uses its five-category race and ethnicity variable (``Other'' excluded), its three-category party question (``Neither'' labelled Independent) and its four-category religion variable.

\paragraph{Disclosure.} Following PRICSSA \citep{seidenberg2023pricssa} and AAPOR's guidance on AI in survey research \citep{aapor2026responsible}: we use the surveys' published final weights and, for Census, its 80 successive-difference replicate weights; no weights were modified. Each survey's sampling, mode and response-rate information is documented by its producer \citep{census2026htops,norc2026chep,pew2021atp}. Our estimands are cell distributions among weighted respondents. Variance for comparisons comes from question-family resampling and, for Census, design replicates.

\section{Prompt}\label{app:prompt}

Every model received a single user message of the form below (line breaks added here for width). Cold prompts omit the ``Real results'' block; sample prompts label the first line with the sample size.

\begin{scriptsize}
\begin{verbatim}
Demographic Profile:

        Feature 1: Age 65+
        Feature 2: Political Party Republican

Real results from this survey for the question below:
    Among all registered voters (sample of 100
    respondents): Strongly approve 11%, Somewhat
    approve 26%, Somewhat disapprove 17%,
    Strongly disapprove 46%

The Task:
Act as a representative modeling this exact
community. You are surveying exactly 1,000
individuals who fit this combined profile.
Distribute these 1,000 individuals across the
multiple-choice options provided below,
reflecting how this specific demographic would
realistically respond.

The Question:
Overall, do you approve or disapprove of the way
Donald Trump is handling his job as president?

Options:
    1. Strongly approve
    2. Somewhat approve
    3. Somewhat disapprove
    4. Strongly disapprove

Output a JSON object with one key, "counts": a
list of exactly 4 integers in the order of the
options, summing to 1000.
\end{verbatim}
\end{scriptsize}

\paragraph{Prompt variants.} Prompts with breakdowns add one line per shown result inside the ``Real results'' block, in the same format: ``Among Age 65+: \ldots'' for rows from the full first third, and, for rows from the 100-person sample, ``Among Age 65+ (25 respondents in the sample): \ldots'' and ``Among Political Party Republican (39 respondents in the sample): \ldots'' for the example above. Sibling-cell prompts add two such lines for cells that each share one feature with the target. The ``other questions'' prompt replaces the block with the cell's real answers to ten other questions from the same wave.

\paragraph{Later variants (Amendments 23 and 26).} \emph{Shift}: the task paragraph begins ``The real result above describes everyone in the survey. People who fit this combined profile may answer differently. Start from that overall result and shift it in the direction, and by the amount, you expect for this group.'', followed by the 1,000-person instruction. \emph{Reversed}: the options in reverse order (the shown result reordered to match) and the two features swapped; counts are mapped back before scoring. \emph{Population line}: cold cell prompts with ``Population: All U.S. adults'' (Census) or ``Population: All registered voters'' (NORC) before the features, as in the cold population prompt. \emph{Noisy rows}: the two one-feature rows computed from the same 100 respondents, unweighted, each with its number of respondents. \emph{Unweighted samples}: either the sample's unweighted overall, labelled as in the main prompts, or MRP's poststratified overall, labelled ``estimate from a sample of 100 respondents, adjusted to the population''.

\section{Implementation details}\label{app:impl}

\paragraph{Models and settings.} API model identifiers: \texttt{claude-opus-5-5} (effort ``low''; its thinking cannot be switched off), \texttt{claude-sonnet-5-5} (thinking off), \texttt{gpt-6.2-sol} (reasoning effort ``low''), \texttt{gpt-6-luna} (reasoning off), and \texttt{gemini-4-carbon} (thinking level ``low''; small-sample conditions, NORC's cold and full-overall prompts, and five NORC rosters); \texttt{claude-haiku-5-5} (thinking off) ran on the pilot only. Locally, \texttt{gemma2:27b} and \texttt{qwen3.5:27b} ran through Ollama on the pilot. The API models used their default temperature and other sampling settings; the local models ran at temperature 0 with at most 160 output tokens, in Ollama's default builds. Output was constrained to a JSON object with a list of counts (maximum 4,000 output tokens for Anthropic and Google models, 2,000 for OpenAI). An invalid, unparsable or refused answer was retried once. No answer remained invalid after the retry, including on partisan and mental-health items. Seeds are fixed per survey and wave; on Census, for example, respondent thirds use $9026+\text{wave}$, the cell order $2030+\text{wave}$ and the subsamples $7000+\text{wave}$. The released code replays all of them exactly. The MRP penalty grid is $\{4,16,64,256\}$ for main effects $\times$ $\{16,64,256,\infty\}$ for interactions ($\infty$: main effects only); the frozen picks for Census and NORC were $(64,64)$ at $n=100$ and $(64,256)$ at $n=400$.

\paragraph{MRP.} A multinomial logistic regression on the sample's respondents (unweighted, as the sample is drawn in proportion to the weights) with every demographic main effect and every two-way interaction between dimensions, with separate ridge penalties for main effects and interactions (maximum a posteriori, L-BFGS). Each dimension enters as a full set of level indicators and each interaction as indicators of the level pairs present, with one coefficient per answer category (no reference level or category), so the penalty does not depend on a coding choice; the category intercepts have precision $10^{-4}$. Predictions are averaged over the cell's own respondents in the first third, weighted, so the cell's mix of other characteristics plays the role of the poststratification frame. Penalties are chosen on earlier data from a grid whose selected values lie inside it. The oracle of Table~\ref{tab:mrp} chooses penalties per question on the held-out reference: on NORC one for party terms and one for the rest, each from $\{0.25, 1, 4, \ldots, 256\}$; on Census the better of separate main and interaction penalties from the grid above and one penalty from that set. A wider grid left the frozen ridge unchanged, and dropping its interactions lowered ESS at 400 (Appendix~\ref{app:robust}).

\paragraph{Anchor and departures.} The arithmetic anchor is $o+\kappa(c-c_0)$, with $o$ the shown overall result, $c$ the model's cold cell answer and $c_0$ its cold population answer, clipped at zero and renormalised; $\kappa$ minimises the noise-corrected squared error on the tuning data over $\{0, 0.05, \ldots, 1.5\}$. For Figure~\ref{fig:departure}, the model's departure is $m=x-o$ (cold: $c-c_0$) and the reference departures are $d_A=p_A-o$ and $d_B=p_B-o$. Summed over targets, the direction is $\sum m\cdot\bar d/(\sum m\cdot m\,\sum d_A\cdot d_B)^{1/2}$ and the size $\sum m\cdot\bar d/\sum d_A\cdot d_B$, with $\bar d=(d_A+d_B)/2$; using $d_A\cdot d_B$ removes the reference noise from the squared true departure. The calibration slope, of the true departure on the model's (1 = calibrated, below 1 = departures too large), is 0.60--0.63 cold for Opus, and 0.98 on Census and 0.77 on NORC anchored. Sol's anchored departures point as well as Opus's but are smaller (size 0.49--0.51). The cold error split of Table~\ref{tab:cold} writes the cold error $(c-p)$ as the level error $(c_0-o)$ plus the departure error $(c-c_0)-(p-o)$; the cross term is twice their product, negative when the two partly cancel.

\paragraph{Hybrid and intervals.} $\lambda=\sum (x-m)\cdot(\bar p-m)/\sum (x-m)^2$ over training targets, clipped to $[0,1]$, with $\bar p=(p_A+p_B)/2$. Per-category intervals are $\hat e\pm1.96\{s^2\hat e(1-\hat e)\}^{1/2}$ with $s^2$ calibrated on earlier data; coverage is checked against the noisy reference by adding $(p_A-p_B)^2/4$. Ratio intervals are percentile intervals from 2,000 resamples; the two-way bootstrap draws independent multinomial weights for question families and for cells (or rosters) and weights each target by their product.

\paragraph{Fay--Herriot comparator.} For category $j$ of cell $d$, the sample's direct estimate is modelled as $\beta_0+\beta_1x_{dj}+u_{dj}+\varepsilon_{dj}$ with the model's estimate $x$ as covariate, sampling variance $x(1-x)/n_d$ and area variance $\sigma^2_u x(1-x)$. The area variance is estimated by adjusted restricted likelihood \citep{li2010adjusted} and intervals use the second-order MSE estimate \citep{prasad1990estimation,datta2000unified}. Each estimated distribution is clipped at zero and renormalised to sum to one.

\section{Additional results}\label{app:robust}

\begin{table}[h]
\centering\small
\resizebox{\columnwidth}{!}{\begin{tabular}{@{}lcccc@{}}
\toprule
 & \multicolumn{2}{c}{First third} & \multicolumn{2}{c}{100-person sample} \\
\cmidrule(lr){2-3}\cmidrule(lr){4-5}
Shown in the prompt & Opus & Sonnet & Opus & Sonnet \\
\midrule
Nothing (cold) & 29 & 16 &  &  \\
Cell's answers to 10 other questions & 36 & 17 &  &  \\
Overall result & 109 & 67 & 61 & 44 \\
\quad + the cell's two one-feature rows & 124 & 101 & 29 & 30 \\
\quad + two sibling cells & 124 & 115 &  &  \\
\midrule
MRP on the same sample & & & 29 & \\
\bottomrule
\end{tabular}
}
\caption{What to put in the prompt (Pew, 14 waves; ESS). One-feature rows: the real results for each of the cell's two features (prompt in Appendix~\ref{app:prompt}). Sibling cells: two cells that each share one feature with the target. ``First third'': rows from the full first third of each wave; ``100-person sample'': rows from about 30 respondents each. MRP here is the earlier subsample study's poststratified regression (main effects only, penalty chosen on the other 13 waves), hence 29 rather than the 32 of Table~\ref{tab:frozen}.}\label{tab:context}
\end{table}

\begin{table}[h]
\centering\small
\resizebox{\columnwidth}{!}{\begin{tabular}{@{}llrrcc@{}}
\toprule
 & & & & \multicolumn{2}{c}{Alone, ratio of ESS to MRP, $n{=}100$} \\
\cmidrule(lr){5-6}
Survey & Cell type & Cells & Targets & Opus 5.5 & GPT-6.2 Sol \\
\midrule
NORC & Minority race & 3 & 324 & 1.54 {\scriptsize[1.27, 1.86]} & 0.91 {\scriptsize[0.81, 1.01]} \\
 & White & 1 & 108 & 1.46 {\scriptsize[1.16, 1.84]} & 1.23 {\scriptsize[1.06, 1.48]} \\
 & With party & 10 & 1080 & 1.41 {\scriptsize[1.15, 1.68]} & 1.19 {\scriptsize[1.00, 1.38]} \\
 & Neither race nor party & 8 & 864 & 1.27 {\scriptsize[1.14, 1.40]} & 1.06 {\scriptsize[0.94, 1.18]} \\
 & \emph{Minority $-$ White (log)} &  &  & 0.05 {\scriptsize[-0.26, 0.30]} & -0.31 {\scriptsize[-0.54, -0.11]} \\
\midrule
Census Sept. & Minority race & 5 & 315 & 1.46 {\scriptsize[1.11, 2.31]} & 0.99 {\scriptsize[0.83, 1.19]} \\
 & White & 2 & 126 & 1.26 {\scriptsize[0.97, 1.66]} & 1.00 {\scriptsize[0.79, 1.25]} \\
 & Neither race nor party & 9 & 567 & 1.47 {\scriptsize[1.27, 1.71]} & 1.32 {\scriptsize[1.15, 1.55]} \\
 & \emph{Minority $-$ White (log)} &  &  & 0.15 {\scriptsize[-0.23, 0.68]} & -0.01 {\scriptsize[-0.32, 0.32]} \\
\bottomrule
\end{tabular}
}
\caption{Who gains, with all tuning on earlier data. Ratio of each model's ESS to MRP's at $n=100$ by cell type, with 95\% intervals, and the paired minority-minus-White difference in log ESS ratio. A cell can belong to two rows (e.g., race $\times$ party), so rows overlap.}\label{tab:whogains}
\end{table}

\begin{figure}[h]
\centering
\includegraphics[width=\columnwidth]{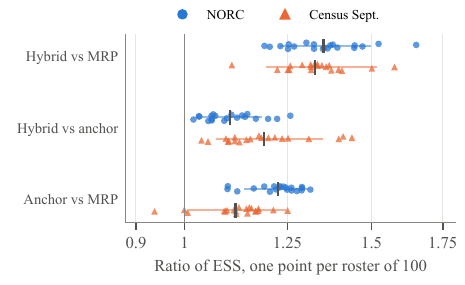}
\caption{Gains across 20 independently drawn rosters of 100 people per survey. Each point is one roster; bars mark the pooled ratio and its 95\% interval, resampling rosters and question families.}\label{fig:rosters}
\end{figure}

\begin{table*}[h]
\centering\small
\caption{Table~\ref{tab:frozen} with GPT-6.2 Sol. Of the 1,008 Census September targets, 928 are on questions also asked in July; the indented rows give the other 80. $^a$Five questions: point estimates only, as five question families are too few for a resampling interval. $^b$Intervals resample rosters and question families. MRP here is the ridge MRP of Section~\ref{sec:est}, as in Tables~\ref{tab:history}--\ref{tab:fh} and Figure~\ref{fig:curve}.}\label{tab:frozenfull}
\resizebox{\textwidth}{!}{\begin{tabular}{lccccc}
\toprule
 & MRP & \multicolumn{2}{c}{Opus 5.5} & \multicolumn{2}{c}{GPT-6.2 Sol} \\
\cmidrule(lr){3-4}\cmidrule(lr){5-6}
Test & ESS & alone & hybrid & alone & hybrid \\
\midrule
Census Sept., tuned on July, $n=100$ & 39 & 1.45 [1.25, 1.74] & 1.45 [1.25, 1.74] & 1.16 [1.03, 1.32] & 1.16 [1.03, 1.32] \\
Census Sept., tuned on July, $n=400$ & 58 & 1.31 [1.09, 1.63] & 1.40 [1.18, 1.70] & 1.06 [0.93, 1.25] & 1.13 [1.00, 1.30] \\
\quad 80 targets without July history$^a$, $n=100$ & 55 & 1.56 & 1.56 & 1.58 & 1.58 \\
\quad 80 targets without July history$^a$, $n=400$ & 97 & 0.82 & 1.00 & 1.14 & 1.35 \\
Pew, tuned on earlier waves, $n=100$ & 32 & 1.94 [1.71, 2.19] & 1.93 [1.71, 2.16] & 1.42 [1.31, 1.55] & 1.41 [1.32, 1.53] \\
Pew, tuned on earlier waves, $n=400$ & 59 & 1.51 [1.31, 1.73] & 1.60 [1.44, 1.77] & 1.16 [1.05, 1.27] & 1.24 [1.17, 1.32] \\
NORC, tuned on Census and Pew, $n=100$ & 44 & 1.38 [1.21, 1.55] & 1.43 [1.27, 1.61] & 1.13 [1.01, 1.26] & 1.16 [1.04, 1.29] \\
NORC, tuned on Census and Pew, $n=400$ & 78 & 1.07 [0.95, 1.20] & 1.30 [1.17, 1.46] & 0.85 [0.77, 0.97] & 1.03 [0.94, 1.14] \\
\midrule
Census Sept., 20 rosters of 100$^b$ & 36 & 1.33 [1.19, 1.51] & 1.33 [1.19, 1.51] & -- & -- \\
NORC, 20 rosters of 100$^b$ & 40 & 1.31 [1.19, 1.45] & 1.35 [1.23, 1.49] & -- & -- \\
NORC groups under 1\%, $n=100$ & 44 & 1.54 [1.31, 1.79] & 1.57 [1.40, 1.72] & -- & -- \\
\bottomrule
\end{tabular}
}
\end{table*}

\begin{table*}[h]
\centering\small
\caption{Census targets whose question was asked in the previous wave (928 targets, wave 2609, tuning on wave 2607 with wave 2605 as its previous wave). ESS in equivalent interviews; last two columns are ratios with 95\% intervals. $^a$MRP + previous wave + model, relative to MRP + previous wave. $^b$Pre-specified version: MRP + tuned update + model, relative to MRP + tuned update.}\label{tab:history}
\begin{tabular}{lccccccc}
\toprule
 & Previous & & Model & MRP + & MRP + previous & \multicolumn{2}{c}{Adding the model, ratio} \\
\cmidrule(lr){7-8}
$n$ & wave & MRP & alone & previous wave & wave + model & to previous wave$^a$ & to tuned update$^b$ \\
\midrule
100 & 63 & 39 & 56 & 93 & 94 & 1.01 [0.88, 1.16] & 1.12 [0.98, 1.30] \\
400 & 63 & 56 & 75 & 113 & 118 & 1.04 [0.91, 1.26] & 1.10 [0.96, 1.31] \\
\bottomrule
\end{tabular}

\end{table*}

\begin{table*}[h]
\centering\small
\caption{Robustness of the 100-respondent comparison. Question-family folds (tuning holds out each family in turn, within the same survey); squared-error reduction against the regression; range of the worth ratio across 20 random re-splits of the reference respondents. Fold tuning differs from Table~\ref{tab:frozen}: MRP's penalties are chosen per fold rather than frozen, and Census pools both waves, hence 1.71 here against 1.45 under frozen tuning.}\label{tab:robust}
\begin{tabular}{lcccc}
\toprule
 & \multicolumn{2}{c}{Opus 5.5 vs.\ MRP, question-family folds} & Squared-error & Re-split range \\
\cmidrule(lr){2-3}
Survey & alone & hybrid & reduction (alone) & (20 re-splits, alone) \\
\midrule
Pew & 1.88 [1.69, 2.10] & 1.89 [1.71, 2.09] & 47\% & -- \\
Census & 1.71 [1.52, 1.97] & 1.71 [1.54, 1.97] & 41\% & 1.63--1.87 \\
NORC & 1.38 [1.20, 1.55] & 1.55 [1.38, 1.73] & 27\% & 1.37--1.38 \\
\bottomrule
\end{tabular}

\end{table*}

\begin{table*}[h]
\centering\small
\caption{The exchange-rate curve (Opus 5.5), with all tuning on earlier data: Census September tuned on July, NORC tuned on Census (so the NORC rows at 100 and 400 differ slightly from Table~\ref{tab:frozen}, which also tunes on Pew). ESS in equivalent interviews; ratio to MRP with 95\% interval; $\lambda$ is the hybrid's fitted share.}\label{tab:curve}
\begin{tabular}{llcccc}
\toprule
Survey & $n$ & MRP & Opus 5.5 alone (ratio) & Hybrid (ratio) & Share $\lambda$ \\
\midrule
Census Sept. & 50 & 25 & 45 (1.78 [1.52, 2.14]) & 45 (1.78 [1.52, 2.14]) & 1.00 \\
 & 100 & 39 & 57 (1.45 [1.25, 1.74]) & 57 (1.45 [1.25, 1.74]) & 1.00 \\
 & 200 & 52 & 69 (1.33 [1.14, 1.58]) & 69 (1.33 [1.14, 1.58]) & 1.00 \\
 & 400 & 58 & 76 (1.31 [1.09, 1.63]) & 81 (1.40 [1.18, 1.70]) & 0.84 \\
 & 800 & 83 & 84 (1.02 [0.86, 1.25]) & 96 (1.16 [1.00, 1.43]) & 0.83 \\
NORC & 50 & 25 & 39 (1.53 [1.37, 1.71]) & 39 (1.53 [1.37, 1.71]) & 1.00 \\
 & 100 & 44 & 61 (1.38 [1.21, 1.55]) & 64 (1.46 [1.29, 1.63]) & 0.91 \\
 & 200 & 61 & 78 (1.29 [1.15, 1.42]) & 89 (1.47 [1.32, 1.63]) & 0.81 \\
 & 400 & 78 & 83 (1.07 [0.95, 1.20]) & 101 (1.30 [1.16, 1.45]) & 0.76 \\
 & 800 & 114 & 95 (0.83 [0.72, 0.95]) & 133 (1.17 [1.02, 1.32]) & 0.68 \\
\bottomrule
\end{tabular}

\end{table*}

\begin{table*}[h]
\centering\small
\caption{Fay--Herriot area-level estimates fitted on the sample's direct cell estimates, with Opus 5.5's estimate as covariate and the area variance from adjusted restricted likelihood. Median $\gamma_d$ is the weight on the direct estimate among cells with sampled members. Ratios of ESS with 95\% intervals; the hybrid is that of Table~\ref{tab:frozen}. This area-level model adds nothing here: at $n=100$ the estimated area variance is so small that it reduces to a rescaled copy of Opus's estimate, and its model-based intervals under-cover. Coverage of per-category 95\% intervals against the held-out reference: Fay--Herriot intervals from the estimated mean squared error, hybrid intervals calibrated on earlier data. The MRP estimate is not used as a covariate, because it shares the direct estimates' sampling errors.}\label{tab:fh}
\resizebox{\textwidth}{!}{\begin{tabular}{lccccccc}
\toprule
 & Area & Median & \multicolumn{3}{c}{Fay--Herriot, ratio of ESS to} & \multicolumn{2}{c}{Coverage (half-width, points)} \\
\cmidrule(lr){4-6}\cmidrule(lr){7-8}
Test & variance & $\gamma_d$ & MRP & Opus alone & hybrid & Fay--Herriot MSE & hybrid, calibrated \\
\midrule
Census Sept., $n=100$ & 0.0022 & 0.01 & 1.45 [1.26, 1.74] & 1.00 [0.98, 1.03] & 1.00 [0.98, 1.03] & 0.70 (3.3) & 0.95 (10.0) \\
Census Sept., $n=400$ & 0.0146 & 0.23 & 1.27 [1.08, 1.53] & 0.96 [0.88, 1.05] & 0.90 [0.83, 0.97] & 0.89 (7.1) & 0.93 (8.3) \\
NORC, $n=100$ & 0.0010 & 0.01 & 1.36 [1.20, 1.53] & 0.99 [0.98, 1.00] & 0.95 [0.94, 0.96] & 0.51 (2.5) & 0.96 (10.8) \\
NORC, $n=400$ & 0.0073 & 0.13 & 1.25 [1.13, 1.38] & 1.17 [1.13, 1.21] & 0.96 [0.92, 0.99] & 0.89 (6.0) & 0.97 (9.4) \\
NORC groups under 1\%, $n=100$ & 0.0443 & 0.04 & 1.52 [1.31, 1.74] & 0.99 [0.93, 1.04] & 0.97 [0.90, 1.04] & 0.99 (16.1) & 0.93 (9.5) \\
\bottomrule
\end{tabular}
}
\end{table*}

\begin{table}[h]
\centering\small
\resizebox{\columnwidth}{!}{\begin{tabular}{@{}lccccc@{}}
\toprule
 & & ESS & \multicolumn{2}{c}{Mean TV} & Paired squared- \\
\cmidrule(lr){4-5}
Survey & $n$ & ratio & MRP & hybrid & error difference \\
\midrule
Census Sept. & 100 & 1.45 & 0.101 & 0.092 & -0.0037 {\scriptsize[-0.0054, -0.0023]} \\
 & 400 & 1.40 & 0.089 & 0.084 & -0.0024 {\scriptsize[-0.0037, -0.0012]} \\
NORC & 100 & 1.43 & 0.094 & 0.078 & -0.0044 {\scriptsize[-0.0056, -0.0030]} \\
 & 400 & 1.30 & 0.071 & 0.064 & -0.0019 {\scriptsize[-0.0027, -0.0011]} \\
\bottomrule
\end{tabular}
}
\caption{The three measures for the hybrid against MRP (all tuning on earlier data): ratio of ESS, mean TV distance of each, and the paired difference in squared distance to the pooled reference (negative favours the hybrid), with 95\% interval.}\label{tab:agree}
\end{table}

\paragraph{Resampling cells as well as questions.} The intervals in Table~\ref{tab:frozen} come from one seeded two-way bootstrap over question families and cells (over rosters and question families for the roster rows). They are wider than question-family intervals but stay above one for the hybrid on both post-cutoff surveys at $n=100$ and $n=400$. Fold-tuned robustness checks are in Table~\ref{tab:robust}. Leaving out one question family at a time, the hybrid's ratio to MRP at $n=100$ ranges from 1.41 to 1.49 on Census (63 families) and from 1.39 to 1.47 on NORC (48 families).

\paragraph{MRP variants (post hoc).} The factor-priors model in Table~\ref{tab:mrp} gives each demographic $d$ its own prior variance $\sigma^2_d$: the mean squared main effect of $d$, after centring, in weakly penalised main-effects fits to the full earlier surveys (Census July for Census; Census July and Pew for NORC). The main-effect penalty for $d$ is $c/\sigma^2_d$, with $c\in\{0.25,0.5,1,2,4\}$ chosen on the same earlier data ($c=4$ for Census at $n=100$, 2 otherwise); interaction penalties keep their frozen values. On NORC the learned variances range from 0.035 for gender to 0.23 for religion, against 0.016 implied by the shared penalty of 64. Stacked with Opus, the factor-priors MRP gives a hybrid of about the same worth as the paper's (Census 57 and 83 at $n=100$ and 400; NORC 65 and 106, against 63 and 101). A wider grid of main-effect penalties (down to 0.25) left the frozen choice unchanged; dropping the interactions gave 44 and 71 on NORC and 39 and 56 on Census at $n=100$ and 400. An earlier variance-components fit, one binomial mixed model per answer category with default priors, fitted by variational Bayes and renormalised, was worth 12--14 interviews at $n=100$; the multilevel fits of Appendix~\ref{app:mlm} replace it. Fitted without clipping, the hybrid's share $\lambda$ is 0.94--1.04 at $n=100$ and 0.75--0.84 at 400.

\begin{figure}[h]
\centering
\includegraphics[width=\columnwidth]{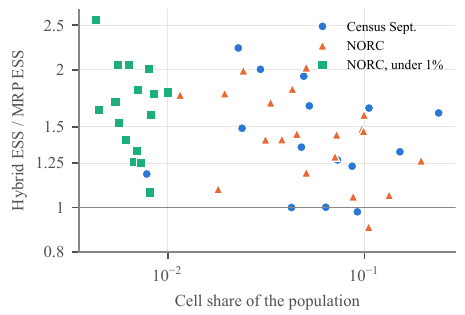}
\caption{Gain against cell size: the hybrid's ESS over MRP's for each cell, pooled over its questions ($n=100$, tuning on earlier data), against the cell's share of the population. The slope of log gain on log share is $-0.08$.}\label{fig:share}
\end{figure}

\paragraph{Answer options and cell size.} Gains vary little with the number of answer options (1.30--1.49$\times$) and rise modestly as cells get smaller (slope of log gain on log cell share $-0.08$ [$-0.13$, $-0.02$]; Figure~\ref{fig:share}).

\paragraph{Design replicates.} On Census, the variance of the pooled reference from the 80 replicate weights, summed over targets, is 19.49, against 21.07 from the split-half formula (ratio 1.08). For wave 2609 under frozen tuning, the paired squared-error difference between Opus and the regression is $-0.00365$ (replicate SE 0.00084) at 100 respondents. For the hybrid at 400 it is $-0.00235$ (SE 0.00062). Scored against the full-weight pooled reference with the replicate variance as the noise correction, the regression is worth 30 interviews at 100 respondents and 40 at 400 (39 and 58 with the split-half correction). Opus alone is 1.30 [1.17, 1.46] times the regression at 100 respondents, and the hybrid 1.24 [1.11, 1.41] times at 400 (1.45 and 1.40 with the split-half correction). 

\paragraph{Simulation of the two noise corrections.} The population has 300,000 synthetic adults. Each takes the demographics of a September respondent drawn with probability proportional to the final weight. Its answer to each of 20 randomly chosen questions is drawn from the weighted answer distribution of real respondents sharing its profile of age, sex, race and ethnicity, education and income, or a coarser profile where fewer than 20 respondents share it. Units thus share demographics but not answers, and every cell distribution is known. Each of 100 simulated surveys draws about 14,000 adults by Poisson sampling, with probabilities inversely proportional to the source respondent's weight. It then rakes the design weights to the population margins of age, sex, race and ethnicity, and education, and splits the sample into thirds as in the paper. Replicate weights come from 80 Rao--Wu bootstrap replicates, each re-raked. We score the paper's 16 September cells with three estimators of different accuracy: the overall result of a 100-person draw, the first third's direct cell estimate, and their average. With equal probabilities, both corrections are unbiased (0.998--1.001 of the true squared error). With unequal weights, before or after raking, the split-half correction gives 0.93--0.99 of the true error, and the replicate-based correction 1.08--1.23. The split-half variance exceeds the replicate variance by a factor of 1.06--1.08, as in the real file (1.08). But the full-weight reference's mean squared error is 1.22--1.26 times its replicate variance, so the replicate-based correction overstates every estimator's error. The ratio of worth between the average and the overall result is 1.83--1.84 in truth, 1.85--1.86 with the split-half correction and 1.68--1.69 with the replicate-based correction. For the direct third against the overall result (0.93--0.94 in truth) the two give 0.90--0.94 and 0.92--0.95. The simulation uses Rao--Wu bootstrap replicates, not HTOPS's successive-difference replicates, so it shows how the two corrections can differ rather than which is right on the real file; we report both Census figures.

\paragraph{Joint intervals.} Per-category intervals calibrated for 95\% coverage cover all categories of a target at once 84--87\% of the time. Calibrated for joint coverage instead, they reach 95\% with half-widths of 12--16 percentage points; the model and hybrid intervals are 2.5--3.8 points narrower than the regression's. In the smallest third of cells, per-category coverage is 0.93--0.95.

\paragraph{Arithmetic anchor at sample sizes.} Table~\ref{tab:frozen} gives the tuned anchor at sample sizes, with the share fitted on July (Census September) or on Census (NORC).

\paragraph{Crosstabs.} Shown the overall result and the two one-feature results from the first third, Opus is close to a log-linear rule whose exponents are fitted on other questions, separately for the party row where party is present (point estimates 0.99 times on NORC and 0.96 on Census). It is 1.07 [1.01, 1.15] times better on the Pew waves.

\paragraph{Second developer.} GPT-6.2 Sol replicates the anchoring effect on every survey. Its small-sample gains over the regression are 1.13--1.42 at 100 respondents. At 400 respondents it falls below the regression on NORC when used alone, and is level with it in the hybrid. Shown the full overall result, Claude Sonnet 5.5 is 17--41\% below Opus (Table~\ref{tab:anchor}). Under frozen tuning at $n=100$ (post hoc), Sonnet alone is 1.22 [1.07, 1.42] times MRP on Census and 1.11 [0.99, 1.22] on NORC, and its hybrid 1.26 [1.11, 1.46] and 1.31 [1.18, 1.44]. At 400, Sonnet alone is 1.02 [0.86, 1.22] and 0.72 [0.63, 0.84] times MRP, and its hybrid 1.16 [1.00, 1.36] and 1.09 [0.99, 1.21]. GPT-6 Luna, OpenAI's small model, pre-specified alongside Sol for the model-strength gradient, beats the overall result as is on every survey, by less than the other models (Table~\ref{tab:anchor}), and is 44--55\% below Opus shown the full overall result. Under frozen tuning at $n=100$, Luna alone is 1.03 [0.92, 1.16] times MRP on Census and 0.93 [0.87, 1.00] on NORC, and its hybrid 1.06 [0.96, 1.18] and 1.08 [1.02, 1.15], with fitted shares of 0.86 and 0.59. At 400, Luna alone is 0.80 [0.65, 0.95] and 0.67 [0.61, 0.75] times MRP, and its hybrid 1.03 [0.97, 1.09] and 1.03 [0.99, 1.08], with shares of 0.38 and 0.24. Table~\ref{tab:familiar} gives the public-versus-post-cutoff gap for every model. Claude Haiku 5.5, run on the pilot wave only, was worth 6 interviews cold and 28 [19, 44] shown the overall result, against 31 [23, 42] for that result as is. Gemma 2 27B and Qwen 3.5 27B, also run on the pilot only, were worth 16 and 13 interviews shown that result.

\begin{table*}[!t]
\centering\small
\begin{tabular}{@{}lcccc@{}}
\toprule
 & MRP & \multicolumn{2}{c}{Carbon, ratio to MRP} & Carbon alone \\
\cmidrule(lr){3-4}
Test & ESS & alone & hybrid & vs.\ Opus alone \\
\midrule
\multicolumn{5}{@{}l}{\emph{Pre-specified (Amendments 22 and 22a)}} \\
Census Sept., $n{=}100$ & 39.3 & 1.31 {\scriptsize[1.10, 1.61]} & 1.32 {\scriptsize[1.11, 1.63]} & 0.90 {\scriptsize[0.78, 1.04]} \\
Census Sept., $n{=}400$ & 57.7 & 1.19 {\scriptsize[0.95, 1.52]} & 1.35 {\scriptsize[1.09, 1.70]} & 0.91 {\scriptsize[0.75, 1.05]} \\
NORC, $n{=}100$ & 44.2 & 0.92 {\scriptsize[0.80, 1.09]} & 1.10 {\scriptsize[0.95, 1.29]} & 0.67 {\scriptsize[0.57, 0.80]} \\
NORC, $n{=}400$ & 77.8 & 0.67 {\scriptsize[0.55, 0.83]} & 0.97 {\scriptsize[0.81, 1.18]} & 0.62 {\scriptsize[0.54, 0.74]} \\
\midrule
\multicolumn{5}{@{}l}{\emph{Post hoc (Amendment 22b)}} \\
NORC, $n{=}100$, share tuned with Pew & 44.2 & -- & 1.09 {\scriptsize[0.95, 1.28]} & -- \\
NORC, $n{=}400$, share tuned with Pew & 77.8 & -- & 0.96 {\scriptsize[0.80, 1.17]} & -- \\
Pew, $n{=}100$ & 32.2 & 1.77 {\scriptsize[1.55, 2.01]} & 1.81 {\scriptsize[1.62, 2.02]} & 0.91 {\scriptsize[0.84, 0.99]} \\
Pew, $n{=}400$ & 58.6 & 1.58 {\scriptsize[1.34, 1.85]} & 1.77 {\scriptsize[1.58, 1.99]} & 1.04 {\scriptsize[0.94, 1.15]} \\
\midrule
\multicolumn{5}{@{}l}{\emph{Five NORC rosters (Amendment 26; 17\% of answers missing, descriptive)}} \\
NORC, rosters 2--6, $n{=}100$ & 39.8 & 1.01 {\scriptsize[0.86, 1.20]} & 1.16 {\scriptsize[1.01, 1.38]} & 0.74 {\scriptsize[0.64, 0.85]} \\
\bottomrule
\end{tabular}

\caption{Gemini 4 Carbon at small samples. Ratios of ESS with 95\% intervals from question-family resamples, all tuning on earlier data. The hybrid's share is fitted on Census July for Census September, and on both Census waves for NORC (post hoc rows: Census and Pew, as for Opus). Last column: Carbon alone against Opus alone on the same targets. Roster row: the five rosters pooled, with intervals from resampling rosters and question families together; MRP's ESS is the mean over the five rosters' own fits, and every column uses only the targets Carbon answered.}\label{tab:gemini}
\end{table*}

\paragraph{Third developer.} Later, we ran Google's Gemini 4 Carbon (stated training cutoff March 2026) on the 100- and 400-respondent conditions of Census and NORC (Amendment 22, written before any Gemini call, and 22a, written after a 24-call smoke test and before any main-run request; 8,192 answers, none invalid), and, post hoc, on the Pew subsample targets (Amendment 22b; 3,696 answers). With Amendment 26 we added its cold and full-overall answers on NORC, the two prompt variants on Census and NORC, and five NORC rosters (Amendment 26). Table~\ref{tab:gemini} gives the small-sample results. On Census, Carbon is not distinguishable from Opus (0.90$\times$ [0.78, 1.04]) and beats MRP alone and in the hybrid, including on the 16 questions new to the questionnaire (log ratio against the fold-tuned statistics 0.27 [0.02, 0.58]). On NORC, alone it is not distinguishable from MRP at $n=100$ (0.92$\times$) and below it at 400 (0.67$\times$); its hybrid is 1.10$\times$ [0.95, 1.29] and 0.97$\times$. Its share, fitted on Census (0.82) or on Census and Pew (0.83), did not detect the shortfall, because Carbon does well on both (on Pew 1.77$\times$ MRP alone at $n=100$, against 1.94$\times$ for Opus) and neither contains a post-cutoff party cell; the share that would have been best on NORC is 0.46. Every model's frozen share exceeded its test-optimal share on both surveys (Census 0.86--1.00 against 0.56--0.79; NORC 0.59--0.94 against 0.42--0.68).

Post hoc, Carbon's shortfall is largest in party cells: alone at $n=100$ it is 0.72$\times$ [0.53, 1.05] MRP in the five Republican cells and 0.89$\times$ [0.60, 1.39] in the Democratic cell, against 1.25$\times$ [1.02, 1.48] in the four Independent cells and 1.07$\times$ [0.96, 1.20] in cells without party (Opus: 1.35, 1.93, 1.43 and 1.33). Its departures are not larger than Opus's along the true direction (cold size slope 0.81 against 0.78) but less well aimed. Its cold cosine is 0.59 [0.50, 0.67] against Opus's 0.70 [0.64, 0.75], a difference of $-0.11$ [$-0.16$, $-0.07$] (pre-specified; $-0.13$ in party cells, $-0.07$ in the others), and its calibration slope is 0.43 against 0.63 cold and 0.57 against 0.77 anchored. Its cold squared error is 78\% level, 52\% departure and $-30\%$ cross term (Table~\ref{tab:cold}). Shown the full first-third overall, Carbon is worth 59 interviews on NORC, against 49 for that overall as is (1.21$\times$ [0.93, 1.64]) and 106 for Opus. Its NORC shortfall does not depend on the prompt: Opus alone over Carbon alone is 1.51$\times$ [1.26, 1.82] with the shift prompt and 1.38$\times$ [1.05, 1.79] with the order reversed (both pre-specified), and Carbon's own ESS changes by at most 2\% (Table~\ref{tab:variants}). On five rosters (descriptive) the ratio is 1.36$\times$ [1.18, 1.55]. Carbon's gain on the public Pew waves exceeds its gain on the post-cutoff surveys by 0.42 [0.24, 0.59] in log ESS, against 0.27 [0.12, 0.41] for Opus; the NORC shortfall drives that gap, so it is not evidence of familiarity.

\paragraph{Who gains, further splits (post hoc).} On NORC at $n=100$, Opus alone is 1.35 [1.05, 1.67] times MRP in the five Republican cells, 1.43 [1.11, 1.79] in the four Independent cells, 1.93 [1.25, 2.84] in the one Democratic cell and 1.40 [1.22, 1.60] in the six cells defined by education. The minority-race versus White contrasts in Table~\ref{tab:whogains} rest on one White cell on NORC and two on Census, for both models. Sol's pre-specified version of that contrast (Amendment 12D, fold-tuned) failed on both surveys: $-0.32$ [$-0.60$, $-0.10$] on Census and $-0.31$ [$-0.52$, $-0.10$] on NORC in log ratio. The frozen version in Table~\ref{tab:whogains} is post hoc.

\FloatBarrier
\section{Multilevel MRP with variances estimated from the sample}\label{app:mlm}

\begin{table*}[h]
\centering\small
\caption{Multilevel MRP with prior variances estimated from each sample (ESS). M1 pre-specified (Amendment 24), M1s reported with it; M2, M2g and M3g post hoc (Amendment 25). $^*$Best variant, chosen on the test data. Calibration slope: truth on estimate, for the ridge and the best variant (below 1: departures too large). Last two columns: Opus's hybrid against the best variant (question-family interval), and the range of hybrids built on each of the five variants.}\label{tab:mlm}
\resizebox{\textwidth}{!}{\begin{tabular}{@{}llcccccccccc@{}}
\toprule
 & & \multicolumn{6}{c}{MRP, ESS} & Calibration slope & Paper's & Paper's hybrid & Hybrid on \\
\cmidrule(lr){3-8}
Survey & $n$ & Ridge & M1 & M1s & M2 & M2g & M3g & ridge / best & hybrid & vs.\ best & each variant \\
\midrule
Census Sept. & 100 & 39 & 25 & 33$^*$ & 28 & 22 & 13 & 1.23 / 0.53 & 57 & 1.74 {\scriptsize[1.48, 2.15]} & 57--59 \\
 & 400 & 58 & 32 & 35 & 40$^*$ & 36 & 24 & 1.10 / 0.53 & 81 & 2.00 {\scriptsize[1.67, 2.51]} & 82--85 \\
NORC & 100 & 44 & 35 & 42$^*$ & 38 & 30 & 14 & 1.04 / 0.80 & 63 & 1.49 {\scriptsize[1.31, 1.68]} & 64--66 \\
 & 400 & 78 & 79 & 83$^*$ & 82 & 77 & 56 & 1.31 / 0.99 & 101 & 1.22 {\scriptsize[1.10, 1.35]} & 100--108 \\
Pew (13 waves) & 100 & 32 & 25 & 30$^*$ & 30 & 23 & 12 & 1.20 / 0.67 & 62 & 2.06 {\scriptsize[1.83, 2.33]} & 64--65 \\
 & 400 & 59 & 39 & 42 & 59$^*$ & 51 & 28 & 1.32 / 0.76 & 94 & 1.58 {\scriptsize[1.40, 1.80]} & 102--110 \\
\bottomrule
\end{tabular}
}
\end{table*}

\paragraph{Models.} All five use the multinomial logit of the paper's MRP (intercepts, the main effects of each demographic and, except in M2 and M2g, all two-way interactions) and the same poststratification. Each block of coefficients (the main effects of one demographic, or the interactions of one pair) has a Gaussian prior with variance $\sigma_b^2$, shared across answer categories. The $\sigma_b$ are estimated from the sample by maximising the Laplace approximation to the marginal likelihood plus a log prior on each $\sigma_b$ (type-II MAP): up to 30 evidence updates, then L-BFGS-B on the exact objective from two or three starts, with $0.001\le\sigma_b\le100$. M1: one variance per block, half-normal(0, 1) prior. M1s: one variance for all main effects and one for all interactions. M2: main effects only, the usual MRP with one random intercept per demographic. M2g and M3g: M2 and M1 with $p(\sigma_b)\propto\sigma_b\exp(-\sigma_b^2/2)$, which is zero at $\sigma_b=0$ (the boundary-avoiding factor of \citealp{chung2013nondegenerate}, times the half-normal). The pure Gamma(2, 0) prior was replaced by this one after a three-question test in which M3g ran to the upper bound, before the main run (Amendment 25a). M1 and the Amendment 25 variants converged on 99.7--100\% of questions and M1s on 96.8--100\%; at penalties shared with the ridge they reproduce its predictions within $10^{-4}$, and all 11,888 replayed samples matched the originals. About 68 CPU-hours, no model calls.

\paragraph{Results.} Table~\ref{tab:mlm} gives the results. With 100 respondents, the half-normal prior puts most variances at the lower bound (in M1, each demographic's main effects in 59--84\% of questions, and the average interaction block in 68--80\%). With all two-way interactions included, the main effects lie in their span, so the fit drops most blocks and shrinks the rest little; its departures are about twice too large (calibration slope 0.37--0.51 at $n=100$, against 1.04--1.23 for the ridge). Amendment 24 wrongly said this prior keeps estimates off zero; its mode is at zero. The boundary-avoiding prior keeps every variance off zero but overstates them (median main-effect $\sigma_b$ 0.40--0.55, against 0.04--0.21 for M2), and its departures are larger still (calibration slope 0.34--0.48 for M2g, 0.20--0.28 for M3g). Only M1s on NORC at 400 beats the ridge (1.07$\times$ [1.02, 1.12]; equivalent under the two-way bootstrap); Table~\ref{tab:mrp} reports the best variant for each survey and sample size. The ridge's penalties, chosen on earlier surveys, borrow strength across questions in a way one 100-person sample cannot. The pre-specified claims held: the paper's hybrid beats M1 at $n=100$ (Census 2.26$\times$ [1.90, 2.79], NORC 1.84$\times$ [1.55, 2.12]) and at 400 (2.54$\times$, 1.28$\times$), and a hybrid built on M1 beats M1 (2.31$\times$, 1.90$\times$). By cell type (party, non-party, minority race, White), the hybrid's ratio to M1 is 1.22--3.91$\times$, with no interval's lower limit below 1.00. Built on any variant, the hybrid reaches 57--59 interviews on Census, 64--66 on NORC and 64--65 on Pew at $n=100$, so it does not depend on which MRP it starts from. Against a single penalty chosen per question from $\{0.25, 1, 4, \ldots, 256\}$, the paper's hybrid is 1.32--1.53$\times$ better at $n=100$ (Census, NORC, Pew).

\FloatBarrier
\section{Additional runs (Amendments 23--26)}\label{app:round3}

\begin{table}[h]
\centering\small
\resizebox{\columnwidth}{!}{\begin{tabular}{@{}llcccc@{}}
\toprule
 & & Census Sept. & \multicolumn{2}{c}{NORC} & Copy rate \\
\cmidrule(lr){4-5}
Model & Prompt & hybrid & alone & hybrid & Census / NORC \\
\midrule
Opus 5.5 & original & 1.45 {\scriptsize[1.16, 2.07]} & 1.38 {\scriptsize[1.15, 1.63]} & 1.46 {\scriptsize[1.22, 1.71]} & 0.18 / 0.10 \\
 & shift from the overall & 1.39 {\scriptsize[1.12, 1.96]} & 1.40 {\scriptsize[1.16, 1.66]} & 1.45 {\scriptsize[1.21, 1.72]} & 0.18 / 0.08 \\
 & reversed order & 1.40 {\scriptsize[1.13, 1.96]} & 1.30 {\scriptsize[1.05, 1.56]} & 1.39 {\scriptsize[1.16, 1.65]} & 0.17 / 0.10 \\
 & + noisy rows & 0.82 {\scriptsize[0.65, 1.02]} & 0.78 {\scriptsize[0.66, 0.95]} & 0.82 {\scriptsize[0.70, 1.00]} & 0.10 / 0.03 \\
\midrule
GPT-6.2 Sol & original & 1.16 {\scriptsize[0.96, 1.48]} & 1.13 {\scriptsize[0.97, 1.34]} & 1.16 {\scriptsize[1.01, 1.38]} & 0.47 / 0.53 \\
 & shift from the overall & 1.22 {\scriptsize[1.01, 1.59]} & 1.29 {\scriptsize[1.11, 1.52]} & 1.31 {\scriptsize[1.13, 1.54]} & 0.19 / 0.12 \\
 & reversed order & 1.15 {\scriptsize[0.95, 1.46]} & 1.14 {\scriptsize[0.98, 1.36]} & 1.18 {\scriptsize[1.03, 1.40]} & 0.46 / 0.51 \\
 & + noisy rows & 0.35 {\scriptsize[0.26, 0.46]} & 0.35 {\scriptsize[0.29, 0.44]} & 0.39 {\scriptsize[0.32, 0.49]} & 0.05 / 0.02 \\
\midrule
Gemini 4 Carbon & original & 1.32 {\scriptsize[1.03, 1.83]} & 0.92 {\scriptsize[0.75, 1.14]} & 1.10 {\scriptsize[0.91, 1.33]} & 0.14 / 0.06 \\
 & shift from the overall & 1.31 {\scriptsize[1.02, 1.84]} & 0.92 {\scriptsize[0.75, 1.13]} & 1.10 {\scriptsize[0.91, 1.32]} & 0.13 / 0.05 \\
 & reversed order & 1.32 {\scriptsize[1.02, 1.79]} & 0.94 {\scriptsize[0.76, 1.16]} & 1.11 {\scriptsize[0.91, 1.35]} & 0.14 / 0.05 \\
\bottomrule
\end{tabular}
}
\caption{Prompt variants and noisy rows at $n=100$ (Amendments 23 and 26; pre-specified). Ratios of ESS to MRP, two-way intervals, tuning on Census only. On Census the shares are 0.97--1.00, so the hybrid is essentially the model alone. Copy rate: share of answers within 0.02 in TV of the shown overall.}\label{tab:variants}
\end{table}

\paragraph{Prompt variants.} Opus's hybrid beats MRP under both variants on both surveys (pre-specified V1; Table~\ref{tab:variants}). Opus alone beats Sol alone on Census under each variant, but on NORC it is equivalent under the shift prompt (1.09$\times$ [0.96, 1.23]) and not distinguishable with the order reversed (1.13$\times$ [0.94, 1.35]), so by our pre-specified rule (V2) we report the developer ranking as prompt-dependent. The shift prompt cuts Sol's copy rate from 0.47 to 0.19 on Census and from 0.53 to 0.12 on NORC; reversing the order does not. Carbon's ESS changes by at most 2\% under either variant (all equivalent), and Opus beats it on NORC under both (V3). Copy rates for the other models are 0.18 and 0.10 (Opus), 0.20 and 0.14 (Sonnet), 0.64 and 0.59 (Luna) and 0.14 and 0.06 (Carbon) on Census and NORC.

\begin{table}[h]
\centering\small
\resizebox{\columnwidth}{!}{\begin{tabular}{@{}lcccccc@{}}
\toprule
 & \multicolumn{3}{c}{Precise rows (full first third)} & \multicolumn{3}{c}{Noisy rows (100-person sample)} \\
\cmidrule(lr){2-4}\cmidrule(lr){5-7}
Model & Census & Census Sept. & NORC & Pew & Census Sept. & NORC \\
\midrule
Opus 5.5 & 0.68 {\scriptsize[0.53, 0.84]} & 0.83 {\scriptsize[0.64, 1.03]} & 3.76 {\scriptsize[3.19, 4.55]} & 0.48 {\scriptsize[0.43, 0.53]} & 0.56 {\scriptsize[0.40, 0.72]} & 0.56 {\scriptsize[0.46, 0.71]} \\
Sonnet 5.5 & 0.72 {\scriptsize[0.57, 0.87]} & 0.85 {\scriptsize[0.65, 1.09]} & 2.16 {\scriptsize[1.57, 3.00]} & 0.68 {\scriptsize[0.60, 0.77]} & -- & -- \\
GPT-6.2 Sol & 0.56 {\scriptsize[0.45, 0.68]} & 0.70 {\scriptsize[0.54, 0.88]} & 3.31 {\scriptsize[2.89, 3.95]} & 0.32 {\scriptsize[0.29, 0.36]} & 0.30 {\scriptsize[0.21, 0.41]} & 0.31 {\scriptsize[0.24, 0.40]} \\
GPT-6 Luna & 1.31 {\scriptsize[1.09, 1.62]} & 1.37 {\scriptsize[1.16, 1.68]} & 2.29 {\scriptsize[1.62, 3.28]} & 0.70 {\scriptsize[0.64, 0.76]} & -- & -- \\
\bottomrule
\end{tabular}
}
\caption{Breakdown rows in the prompt: paired ratio of ESS to the same model shown the overall result alone. Precise rows: the two one-feature results from the full first third (Amendments 8 and 9). Noisy rows: the same rows from the 100-person sample (Pew: Amendments 6 and 11; Census and NORC: Amendment 23, Opus and Sol only). Question-family intervals; two-way for the post-cutoff noisy rows.}\label{tab:rows}
\end{table}

\paragraph{Breakdown rows.} Precise one-feature rows, a condition pre-specified in Amendments 8 and 9 but compared with the overall result alone only now (post hoc), help every model on NORC and hurt all but Luna on Census over both waves; on September alone only Sol's loss is distinguishable (Table~\ref{tab:rows}). Noisy rows from the 100-person sample hurt every model on Pew at $n=100$, and Opus and Sol on Census September and NORC (pre-specified R1); with them Opus is 0.82$\times$ [0.65, 1.02] MRP on Census and 0.78$\times$ [0.66, 0.95] on NORC. At $n=400$ on Pew, noisy rows are equivalent for Sonnet (0.96$\times$) and help Luna (1.15$\times$ [1.03, 1.29]), but still hurt Opus (0.64$\times$) and Sol (0.51$\times$).

\begin{table}[h]
\centering\small
\resizebox{\columnwidth}{!}{\begin{tabular}{@{}lccccc@{}}
\toprule
 & \multicolumn{3}{c}{Share of cold squared error} & & Departure \\
\cmidrule(lr){2-4}
Cold prompts & level & cross & departure & Total & cosine \\
\midrule
Census, Opus, as in Table~\ref{tab:anchor} & 92\% & -39\% & 47\% & 35.2 & 0.62 \\
Census, Opus, population line, two draws & 103\% & -46\% & 43\% & 31.0 & 0.67 \\
NORC, Opus, as in Table~\ref{tab:anchor} & 83\% & -16\% & 33\% & 57.4 & 0.70 \\
NORC, Opus, population line, two draws & 85\% & -16\% & 31\% & 54.7 & 0.73 \\
NORC, Gemini 4 Carbon, as in Table~\ref{tab:anchor} & 78\% & -30\% & 52\% & 69.0 & 0.59 \\
\bottomrule
\end{tabular}
}
\caption{Cold squared-error split: shares of the noise-corrected total in the level, cross and departure terms, the total, and the cosine between the model's and the true departure. Population line: the cold cell prompt names the population, and the population answer averages two draws (Amendment 23.2).}\label{tab:cold}
\end{table}

\paragraph{Cold prompts with the population line.} The cold cell prompts lacked the population line of the population and anchored prompts, so on NORC (registered voters) the cold split mixed group effects with a change of population. With the line, and the population answer averaged over two byte-identical draws, the level term is still the largest and above half of the total (pre-specified C1; Table~\ref{tab:cold}). Averaging the two draws alone moves the level share by at most two points. The rebuilt arithmetic anchor is not distinguishable from MRP on Census (1.08$\times$ [0.87, 1.40]) and above it on NORC (1.26$\times$ [1.09, 1.45]); Opus alone beats it on Census (1.34$\times$ [1.07, 1.79]) and is equivalent to it on NORC (1.10$\times$ [0.98, 1.21]).

\paragraph{Unweighted samples.} For each question, 100 respondents were drawn with equal probability, without replacement and ignoring the weights, from the first third (Amendment 23.4). Their unweighted overall is 0.070 (Census) and 0.078 (NORC) in mean TV from the weighted first third, against 0.050 and 0.058 in the main design; MRP's poststratified overall is barely closer (0.068, 0.076). MRP fitted to these samples is worth 31 interviews on both surveys (39 and 44 in the main design), and their overall used as is falls below it (0.85$\times$, 0.83$\times$). Opus's hybrid beats it by 1.67$\times$ [1.27, 2.48] on Census and 1.61$\times$ [1.38, 1.84] on NORC when shown the raw overall (pre-specified S1), and the poststratified arm is equivalent to the raw arm (1.01$\times$ and 1.00$\times$; S2).

\begin{table*}[h]
\centering\small
\caption{Public versus post-cutoff gap and Census question novelty, in log ESS ratio with 95\% intervals (fold-tuned statistics). L1: shown the full overall vs that overall as is. L2: shown a 100-person sample's overall vs the best fold-tuned statistics on that sample. Gap: Pew minus the mean of Census and NORC. Carbon's L1 condition was run on NORC only, so only its L2 gap is shown. Census: both waves.}\label{tab:familiar}
\begin{tabular}{@{}lcccccc@{}}
\toprule
 & \multicolumn{2}{c}{Pew minus post-cutoff} & \multicolumn{4}{c}{Census: new (16) and tracker (47) questions} \\
\cmidrule(lr){2-3}\cmidrule(lr){4-7}
Model & L1 & L2 & L1 new & L1 tracker & L2 new & L2 tracker \\
\midrule
Opus 5.5 & 0.34 {\scriptsize[0.10, 0.57]} & 0.27 {\scriptsize[0.12, 0.41]} & 0.53 {\scriptsize[0.21, 1.07]} & 1.15 {\scriptsize[0.88, 1.47]} & 0.27 {\scriptsize[0.10, 0.53]} & 0.71 {\scriptsize[0.56, 0.89]} \\
Sonnet 5.5 & 0.21 {\scriptsize[-0.03, 0.49]} & 0.12 {\scriptsize[-0.05, 0.30]} & 0.35 {\scriptsize[0.01, 0.87]} & 0.96 {\scriptsize[0.70, 1.27]} & 0.20 {\scriptsize[0.01, 0.43]} & 0.53 {\scriptsize[0.37, 0.70]} \\
GPT-6.2 Sol & 0.31 {\scriptsize[0.12, 0.51]} & 0.18 {\scriptsize[0.07, 0.30]} & 0.46 {\scriptsize[0.17, 0.85]} & 0.97 {\scriptsize[0.70, 1.27]} & 0.11 {\scriptsize[-0.06, 0.30]} & 0.42 {\scriptsize[0.29, 0.57]} \\
GPT-6 Luna & 0.12 {\scriptsize[-0.14, 0.38]} & 0.08 {\scriptsize[-0.08, 0.24]} & 0.04 {\scriptsize[-0.34, 0.40]} & 0.52 {\scriptsize[0.29, 0.77]} & -0.02 {\scriptsize[-0.17, 0.15]} & 0.19 {\scriptsize[0.08, 0.30]} \\
Gemini 4 Carbon & -- & 0.42 {\scriptsize[0.24, 0.59]} & -- & -- & -- & -- \\
\bottomrule
\end{tabular}

\end{table*}

\paragraph{Familiarity and new questions.} Table~\ref{tab:familiar} reports the public-versus-post-cutoff gap with one definition for every model. It is above zero for Opus and Sol, not distinguishable from zero for Sonnet and Luna, and largest for Carbon, whose NORC shortfall drives it. The surveys differ in topic, period, demographics and baseline strength, and Pew was our development set, so the gap is not a clean measure of familiarity. On Census every model gains less on the 16 new questions than on the 47 tracker questions under both definitions. Against frozen MRP at $n=100$ (Section~\ref{sec:history}) the difference is not detectable for Opus.

\FloatBarrier
\section{Dated analysis log}\label{app:prereg}

The analysis log records the design rules and 26 amendments. Amendments 1--15, 19, 22--24 and 26 were each written before the outcomes they governed were computed (12a after a first fit but before rescoring), and 22a after a 24-request smoke test but before any main-run request. Amendments 16--18 and 20 record post hoc analyses after they were run. Amendments 22b and 25 were written before their runs but after the results that prompted them, and are labelled post hoc. Amendment 21 records a late collection. The log is the analysts' own and mostly written within three days, so it documents the order of decisions rather than providing the guarantees of a public registration. The pilot rules (dated 1 December 2026) and Amendment 1 (undated) precede all model output. Amendments 2--20 are dated 2 December 2026 and Amendments 21--26 3 December. Model calls were submitted on 1--3 December 2026; GPT-6 Luna's batches finished late and were collected on 3 December, when one failed request was re-sent. No model call was made after 3 December. The writing pass of 4 December added post hoc reporting of answers already collected (marked below). The dated log is in the supplementary material; labels such as V1, R1 or 23.2 refer to its numbered claims and parts. The sequence was:
\begin{enumerate}
\item pilot rules and Amendment 1: a pilot on local models (Pew wave 26);
\item Amendments 2--4: frontier models on the pilot;
\item Amendment 5: the 14-wave Pew scale-up;
\item Amendments 6 and 6a: small samples;
\item Amendment 7, reduced in 7a and 7b: the frozen predictions (Appendix~\ref{app:frozen});
\item Amendments 8 and 9: replications on Census and NORC;
\item Amendments 10 and 11: the second developer;
\item Amendments 12 and 12a: MRP, the hybrid, intervals, crosstabs and who gains;
\item Amendments 13 and 13a: the exchange-rate curve, run on Opus only (13a, before scoring), which dropped Sol's part of its claim at 50 respondents;
\item Amendments 14 and 15: two rounds of robustness analyses after internal review (frozen tuning, rosters, rare groups, history comparators, design replicates);
\item Amendments 16--18, post hoc: splits by question history and novelty, the frozen curve, the Fay--Herriot comparator, design-based worth and its simulation, simple baselines, the departure decomposition, the MRP checks and the respondent exchange rate;
\item Amendment 19: 18 more NORC and 15 more Census rosters (20 per survey), with its claim written before any new answer was collected (the hybrid beats MRP in most NORC rosters and the pooled interval lies above one; both held), and repeated MRP samples for the exchange rate;
\item Amendment 20, post hoc, prompted by a simulated review panel: MRP with demographic-specific priors, calibration slopes, Sonnet at small samples, leave-one-family-out checks, the paired published-versus-new contrast and the party splits;
\item Amendment 21: GPT-6 Luna, pre-specified in Amendments 10 and 11, collected after the first draft and scored by the unchanged scripts, with its frozen small-sample rows added post hoc; and the reporting of Claude Haiku 5.5, run on the pilot (Amendments 2--4);
\item Amendment 22,  Gemini 4 Carbon as a third developer, reduced on cost to the 100- and 400-respondent conditions before any main-run request (22a); 22b, post hoc after the NORC result: Carbon on the Pew subsample targets;
\item Amendment 23, two prompt variants for Opus and Sol, the cold prompts with a population line and a second population draw, noisy rows on Census and NORC, and unweighted samples (Appendix~\ref{app:round3});
\item Amendment 24, from the same review: a multilevel MRP with variances estimated from the sample, its claims written before any fit; Amendment 25, post hoc after its results: three more variants, with the prior of two of them changed after a three-question test and before the main run (25a; Appendix~\ref{app:mlm});
\item Amendment 26, Carbon on five NORC rosters with a check of the hybrid share from the analyst's sample, under the two prompt variants, and cold on NORC. A note added before any roster answer was returned records that the check was degenerate and fixes a post hoc reading of a second version.
\end{enumerate}
\paragraph{Status of each result.} \emph{Pre-specified}, in that the amendment governing it was written before it was computed: the anchoring comparison (Table~\ref{tab:anchor}); the model and hybrid against MRP at 100 and 400 respondents, under frozen tuning on Census and NORC (Table~\ref{tab:frozen}, Amendments 12 and 15); the rosters and their claim (15 and 19); the rare groups (15); the history comparison (15); Opus shown the full overall result against the tuned anchor, with its share tuned across folds (15; above on both surveys: 1.61$\times$ [1.36, 1.96] on both Census waves and 1.10$\times$ [1.01, 1.20] on NORC); the context ablation (2--5); who gains (part D of 12); the fold-tuned exchange-rate curve (13); Luna's anchoring and comparisons with the fold-tuned statistics (10 and 11; no claim attached to Luna); Carbon against MRP and the fold-tuned statistics on Census and NORC (22 and 22a); the prompt variants, the cold split with the population line, the noisy rows on Census and NORC and the unweighted samples (23); M1 and M1s (24); Carbon under the prompt variants and cold on NORC (26); and the check from the analyst's sample (26). \emph{Post hoc}: the frozen curve and the respondent exchange rate; the arithmetic anchor at sample sizes and the overall-result baseline; the departure decomposition and calibration slopes; the earlier MRP variants of Table~\ref{tab:mrp}; who gains under frozen tuning; the novelty splits; design-based worth and its simulation; the Fay--Herriot comparator; the two-way bootstrap; Sonnet and Luna at small samples under frozen tuning; the party splits; Carbon's party-cell split (after 22a), Pew results and NORC re-tuning (22b); the tuned anchor with its share frozen on earlier data (16.4; reported in Section~\ref{sec:anchorres}); M2, M2g and M3g and the choice of the best variant (25); the slope version of the check from the analyst's sample (26, fixed before Carbon's roster answers arrived); and, from the writing pass, the paired comparisons for the precise rows and for the noisy rows on Pew (conditions run under Amendments 6, 8, 9 and 11 but not compared before), the copy rates of Sonnet and Luna, and the frozen against test-optimal shares; and, from the final check, the draw-to-draw noise from repeated identical prompts.

Claims that failed or were withdrawn:
\begin{itemize}
\item that models beat the plain average of real one-feature results on the pilot wave (Amendments 2--4), and, on the Pew scale-up, the opposite claim that none does (Amendment 5);
\item that one real result is enough for Opus, so that one-feature rows add no gain on the Pew scale-up (Amendment 5; unresolved, 1.14$\times$ [0.97, 1.36]);
\item that the cell's answers to ten other questions add nothing (Pew scale-up; Section~\ref{sec:context});
\item that the model combines crosstabs better than a fitted statistical rule;
\item that the model adds to previous-wave history under frozen tuning;
\item Sol's gain over the regression on the 16 Census questions new to the questionnaire (no results published before July 2026; distinct from the five questions not asked in July);
\item Opus (equivalent, not above) and Sol (below) against the fold-tuned statistics at 400 respondents on NORC;
\item Sol's part of the curve claim at 50 respondents, withdrawn before scoring when the curve was run on Opus only (13a);
\item that Carbon alone and its hybrid beat MRP on NORC (alone: not distinguishable at 100, below at 400; hybrid: not distinguishable at 100, equivalent at 400), and Carbon on NORC against the fold-tuned statistics (unresolved at 100 respondents, below them at 400);
\item that Sol's gains are as large in minority-race cells as in White cells (it failed on both surveys; under frozen tuning, post hoc, it fails on NORC only);
\item that Opus alone beats Sol alone under each prompt variant (it failed on NORC, so the developer ranking depends on the prompt);
\item that a share estimated from the analyst's sample flags Carbon and protects its hybrid without harming Opus's (Amendment 26: degenerate, and below Opus's frozen hybrid; Carbon's two parts are void, see below);
\item the reading of the slope in part D of Amendment 12 as exaggeration by cold models, withdrawn because it mixed level error with group departures and is attenuated by noise (Section~\ref{sec:anchorres}).
\end{itemize}

\FloatBarrier
\section{Frozen predictions}\label{app:frozen}

To give a prospective test, Opus predictions were generated on 2 December 2026 for 24 two-feature cells. They cover 40 questions with no earlier trend data, asked of all adults in Pew American Trends Panel waves 196, 197, 198, 200 and 203 (July--November 2026). Each prediction was made cold and with Pew's published overall result. The question lists, prompts and answers are fingerprinted (SHA-256) and will be scored when Pew releases the respondent files. They are not yet a result, and no conclusion in this paper uses them. The freeze was recorded on 2 December 2026 at 11:11 EST, when the newest downloadable respondent file was from wave 169 (April--May 2025). Its three main files have these SHA-256 fingerprints; the per-wave question files are fingerprinted in the supplementary material.
\begin{itemize}[nosep,leftmargin=*]
\item \texttt{targets.json}, the 960 targets (40 questions $\times$ 24 cells): {\small\url{2fc5bf8bf6f29fa907a8095d108d47a5ff2c7a948c02b374d1a6596d91b1e3c4}}
\item \texttt{cells.json}, the 24 cells and their selection rule: {\small\url{5dc3909cdc05a810ff121518da27f4c7665e0257e2a49a2faa6412de6f0d7383}}
\item \texttt{answers\_claude-opus-5-5.jsonl}, Opus's 1,920 answers (cold, and shown Pew's overall): {\small\url{b1b51bab45506803190e9c61025dcb412d4c466a41b58e1891409eba97367467}}
\end{itemize}

\end{document}